\documentclass[letterpaper]{article} 
\usepackage[preprint]{aaai2027}
\usepackage[hyphens]{url}  
\usepackage{graphicx} 
\usepackage{natbib}  
\usepackage{caption} 
\usepackage{algorithm}
\usepackage{algorithmic}

\usepackage{newfloat}
\usepackage{listings}
\DeclareCaptionStyle{ruled}{labelfont=normalfont,labelsep=colon,strut=off} 
\floatstyle{ruled}
\newfloat{listing}{tb}{lst}{}
\floatname{listing}{Listing}

\usepackage{booktabs}

\title{Similar yet Better Apart:\\
Learning Routable and Specialized CLIP Experts for General Continual Learning}
\author{
    QI Cheng\textsuperscript{\rm 1,2}\equalcontrib,
    Kanglei Zhou\textsuperscript{\rm 1}\equalcontrib,
    Hongwei Yan\textsuperscript{\rm 1},
    Liyuan Wang\textsuperscript{\rm 1}\thanks{Corresponding author.}
}
\affiliations{
    \textsuperscript{\rm 1}Tsinghua University \,\,\, \textsuperscript{\rm 2}Shanghai Jiao Tong University\\
    cheng\_qi@sjtu.edu.cn, zhoukanglei@tsinghua.edu.cn\\
    yanhw22@mails.tsinghua.edu.cn, liyuanwang@tsinghua.edu.cn
}

\usepackage{amsmath}
\usepackage{amssymb}
\usepackage{multirow}
\usepackage{subcaption}
\usepackage[hidelinks,hypertexnames=false]{hyperref}
\usepackage{cleveref}
\newcommand{\myPara}[1]{\noindent\textbf{#1}}

\crefname{figure}{Fig.}{Figs.}
\Crefname{figure}{Fig.}{Figs.}
\crefname{table}{Tab.}{Tabs.}
\Crefname{table}{Tab.}{Tabs.}

\begin{document}

\copyrightyear{2027}
\maketitle

\begin{abstract}
Pretrained vision-language models have shown strong continual adaptation under well-defined task sessions, yet real-world data often arrive as evolving online streams. In general continual learning, blurry task boundaries and unavailable task identities make the organization and routing of specialized experts particularly challenging. Existing methods commonly organize experts around temporal sessions, even though when a class appears does not necessarily indicate where it belongs. A natural alternative is to group similar classes together, but our empirical study reveals a counterintuitive dilemma: similar classes make an expert easy to route but hard to specialize, whereas diverse classes make it easy to specialize but hard to route. This exposes an intrinsic routability-specialization trade-off. In this work, we propose \textbf{MOSAIC}, an innovative approach for the \textbf{M}apping and \textbf{O}rganization of \textbf{S}pecialized experts via \textbf{A}ffinity and \textbf{I}nter-class \textbf{C}ompetition. MOSAIC preserves visual-semantic affinity for reliable routing while dispersing strongly competing classes to facilitate within-expert discrimination. It further combines an early-frozen shared basis with paired vision-language experts and routes each input by mapping its class posterior through a fixed class-to-expert assignment. Extensive experiments under the Si-Blurry protocol demonstrate that MOSAIC effectively balances routing and specialization, achieving strong general continual learning performance without replaying historical raw images, while an offline ensemble of its learned experts improves zero-shot transfer over frozen CLIP without any target-domain training. 

\end{abstract}

\begin{links}
    \par\textbf{Code} --- \url{https://github.com/qicheng04ruoguchai/MOSAIC-CLIP}
\end{links}

\section{Introduction}

\begin{figure}
    \centering
    \includegraphics[width=\linewidth,clip,trim=25 45 25 40]{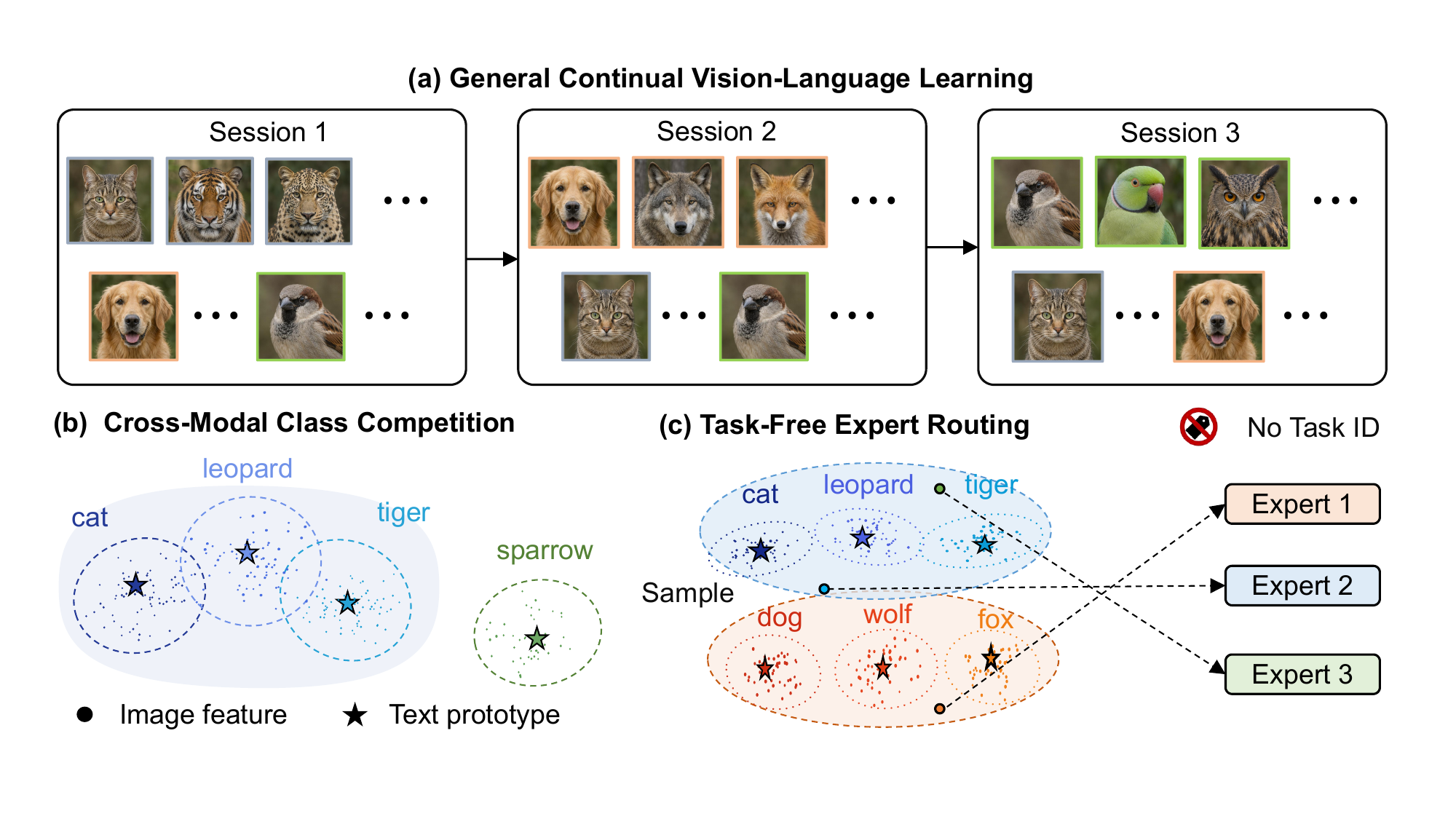}
    \caption{
\textbf{Challenges of vision-language GCL.}
(a) Raw images arrive in a single pass through blurry sessions, where classes may disappear and recur.
(b) Classification involves cross-class competition between image features and text prototypes of exposed classes, with semantically similar classes forming stronger competitors.
(c) Parameter-isolated experts localize online adaptation without task identity, which requires input-dependent expert routing.
}
    \label{fig:teaser}
    \phantomsubcaption\label{fig:teaser-a}
    \phantomsubcaption\label{fig:teaser-b}
    \phantomsubcaption\label{fig:teaser-c}
\vspace{-0.2cm}
\end{figure}

Pretrained vision-language models such as CLIP~\cite{radford2021clip}
provide transferable representations by aligning visual concepts with
language semantics. However, adapting such models to continuously
evolving environments remains largely unexplored. Existing continual
vision-language learning methods~\cite{huang2025mind,ni2023continual,
wu2025synthetic,yu2024moeadapters} are mainly developed under structured
class- or domain-incremental protocols with explicit task boundaries,
which do not reflect realistic scenarios where data arrive as
non-stationary online streams. General continual learning (GCL)
~\cite{moon2023siblurry,kang2025misa} addresses this setting through single-pass data streams, blurry task boundaries, and unavailable task identities at inference. In this work, we study \textbf{vision-language
GCL}, where pretrained vision-language models continuously adapt to
evolving concepts while preserving the coupled alignment between image
representations and text prototypes. Unlike conventional GCL methods
that mainly adapt visual representations~\cite{yan2026flyprompt,
kang2025misa,sun2026mepo}, vision-language GCL introduces unique and under-explored
challenges: online updates can reshape the global competition between
image representations and all exposed text prototypes, while blurry
boundaries provide no task cues for retrieving appropriate adaptation
modules (see \cref{fig:teaser}).

Parameter-isolated modules provide a natural way to localize adaptation while preserving pretrained representations, as exemplified by L2P \cite{wang2022l2p}, DualPrompt \cite{wang2022dualprompt}, CODA-Prompt \cite{smith2023coda}, and MoE-Adapters \cite{yu2024moeadapters}. Existing modular methods either associate specialized parameters with predefined tasks~\cite{wang2022dualprompt,khan2023introducing,yu2024moeadapters} or learn their retrieval over well-delimited task sequences~\cite{wang2022l2p,smith2023coda}. Neither assumption transfers naturally to GCL. Temporal proximity does not imply semantic relatedness, and blurry classes may disappear and reappear across different sessions~\cite{moon2023siblurry,kang2025misa}. Organizing experts by session can therefore scatter the knowledge of one class across multiple parameter subsets, making its ownership depend on when it appears rather than what it represents. This shifts the central question from how to create more experts to how classes should be allocated among them. Without reliable task structure, a natural alternative is to organize experts from class-level evidence, with similarity-based grouping being the most immediate choice. However, \textbf{should all similar classes belong to the same expert?}

Our empirical study provides a negative answer. As shown in \cref{fig:findings}, strong expert specialization does not guarantee reliable non-oracle prediction, because expert knowledge must first be correctly retrieved. Session-based ownership is also unreliable: sessions reflect arrival time rather than knowledge structure, and their noisy partitions split recurring classes across experts. 
The comparisons in \cref{fig:findings-c} reveal a \textbf{routability--specialization trade-off} in this setting.
Grouping similar classes yields coherent visual-semantic evidence and better routing, but these classes are often strong hard negatives in CLIP’s cross-modal space, hindering within-expert specialization. Grouping more diverse classes sharpens internal decision boundaries but weakens evidence for expert identification. Effective expert allocation must therefore go beyond temporal sessions and pure similarity, jointly considering which classes are related and which compete.

To address this trade-off, we propose \textbf{MOSAIC}, a framework for the \textbf{M}apping and \textbf{O}rganization of \textbf{S}pecialized experts via \textbf{A}ffinity and \textbf{I}nter-class \textbf{C}ompetition.
Rather than recovering predefined tasks or clustering classes by similarity alone, MOSAIC constructs a functional partition of the exposed class space. It combines frozen visual statistics, frozen-CLIP response
profiles, and textual prototypes to preserve the affinity
required for reliable routing, while using class confusion
to disperse strong competitors across experts. Under an explicit capacity constraint, the resulting experts remain coherent enough to identify and discriminative enough to specialize. Once established, each class-to-expert assignment remains fixed, allowing recurring classes to update the same expert regardless of when they appear in the stream, thereby consolidating class knowledge consistently.

Our contributions are three-fold. 
(1) We establish a continual CLIP adaptation benchmark under GCL and empirically identify a \textbf{routability--specialization trade-off}: similar class groups facilitate expert routing but hinder fine-grained specialization, whereas diverse groups exhibit the opposite behavior.
(2) We propose \textbf{MOSAIC}, which combines persistent class ownership with competition-aware allocation and uses visual-semantic affinity to support routing.
(3) Extensive experiments under the Si-Blurry protocol~\cite{moon2023siblurry,kang2025misa} show MOSAIC's strong end-to-end accuracy and competitive knowledge retention.
\section{Related Work}

\myPara{Continual Learning (CL).} CL acquires knowledge from non-stationary data while retaining previously learned concepts \cite{wang2023hierarchical,wang2024comprehensive,vandeven2022three,wang2024scarf,zhou2025asal}. Conventional methods mitigate forgetting through replay \cite{buzzega2020dark}, regularization \cite{james2017ewc,zhou2024magr,zhou2026amagr}, or distillation \cite{li2017learning}. With pretrained models, recent work increasingly freezes the backbone and adapts lightweight parameters. L2P retrieves input-conditioned prompts~\cite{wang2022l2p}, DualPrompt separates shared and task-specific prompts~\cite{wang2022dualprompt}, and CODA-Prompt composes decomposed prompt components~\cite{smith2023coda}. RanPAC instead accumulates class prototypes in a frozen projected space~\cite{mcdonnell2023ranpac}, while InfLoRA learns low-rank subspaces to reduce interference~\cite{liang2024inflora}. Although effective, these methods are primarily evaluated on structured task sequences and do not explicitly determine which classes should share a parameter-isolated specialist. We instead study expert composition when task structure is unavailable.

\myPara{General Continual Learning (GCL).} GCL~\cite{sun2026mepo,sun2026mepopp,yan2026flyprompt,yan2026hiermod,moon2023siblurry,kang2025misa} considers single-pass online streams with blurry boundaries and no task identities at inference. Si-Blurry instantiates this setting by allowing class distributions to vary stochastically across sessions~\cite{moon2023siblurry}. Online-LoRA detects distribution shifts from loss dynamics and regularizes online low-rank updates~\cite{wei2025onlinelora}, while MISA improves replay-independent prompt adaptation through initial-session adaptation and non-parametric logit masking~\cite{kang2025misa}. These methods focus on stabilizing updates but leave expert organization underexplored. Session-based allocation can scatter recurring classes across experts, whereas similarity-based grouping concentrates confusable classes. We identify the routability-specialization trade-off and formulate expert composition as a distinct problem in GCL.

\myPara{Vision-Language Models (VLMs).} VLMs align image and text representations to support transferable zero-shot recognition~\cite{wang2026langsplatw,wang2025archgpt}. CLIP~\cite{radford2021clip} has become a common foundation for continual vision-language learning. ZSCL uses reference-data distillation and weight averaging~\cite{zheng2023zscl}; CLAP4CLIP models task-specific visual-guided text features~\cite{jha2024clap4clip}; C-CLIP combines multimodal low-rank adaptation with knowledge consolidation~\cite{liu2025cclip}; and MG-CLIP preserves and compensates for the evolving modality gap during continual adaptation~\cite{huang2025mind}. Modular methods further introduce domain-specific prompts~\cite{nicolas2023mopclip} or task-dependent adapters~\cite{yu2024moeadapters}. However, these methods primarily assume structured tasks or domains, leaving continual vision-language learning under GCL underexplored. 
\section{Problem Formulation and Empirical Analysis}
\label{sec:problem}

\myPara{Vision-Language GCL Setting.}
We study vision-language GCL over a single-pass data stream
$\mathcal S=\{\mathcal B_n\}_{n=1}^{N}$, where
$\mathcal B_n=\{(x_i,y_i)\}$ denotes the batch observed at
step $n$. Each raw image arrives once, and continual expert
adaptation does not revisit historical raw images.
$\mathcal C_n$ denotes the classes exposed up to step $n$.
The stream evolves through blurry transitions, where classes
may disappear and reappear and temporally adjacent samples
need not follow a coherent semantic distribution.
Unlike visual-only GCL \cite{yan2026flyprompt,kang2025misa},
vision-language GCL considers pretrained vision-language models with
coupled visual and textual encoders. Given an image, the model predicts
its class by comparing visual representations with the text prototypes
of all exposed classes. Therefore, continual adaptation must preserve
not only visual representations but also the cross-modal alignment
between image features and language semantics.

\myPara{Challenges of Vision-Language GCL.}
Vision-language GCL poses challenges beyond conventional visual GCL. Because predictions rely on relative similarities between images and all text prototypes, online updates can reshape global cross-modal class competition, causing interference beyond current samples. In addition, blurry task transitions and missing task identities prevent explicit selection of suitable adaptation parameters at inference. Thus, an effective vision-language GCL model needs localized adaptation to limit cross-modal interference and task-free knowledge retrieval to choose appropriate adaptation capacity.

\myPara{Expert-Based Adaptation.}
Parameter-isolated experts offer a natural means of localizing online adaptation. Starting from frozen CLIP vision and text encoders, we maintain
$M$ lightweight paired experts $\mathcal{E}=\{E_e\}_{e\in[M]}$, where $[M]=\{1,\ldots,M\}$. Expert $E_e$ adapts both modalities and produces
expert-conditioned representations $f_{\mathrm v}^{e}(x)$ and $f_{\mathrm t}^{e}(p_c)$, with $p_c$ denoting the prompt for class $c$.
A class-to-expert assignment $g_n:\mathcal{C}_n\rightarrow[M]$ specifies
which expert learns each class, while an input-dependent router $r$ selects an expert at inference:
\begin{align}
    \hat e &=\arg\max_{e\in[M]} r_e(x),
    \\
    \hat y &=\arg\max_{c\in\mathcal{C}_n}
    \operatorname{sim}\!\left(
        f_{\mathrm v}^{\hat e}(x),
        f_{\mathrm t}^{\hat e}(p_c)
    \right).
    \label{eq:expert_prediction}
\end{align}
Thus, allocation determines where class knowledge is learned, whereas routing
determines whether the appropriate knowledge can be retrieved. This decomposition raises two questions: whether temporal sessions provide valid expert ownership, and, if not, which classes should share an expert.

\begin{figure}
    \centering
    \includegraphics[width=\linewidth]{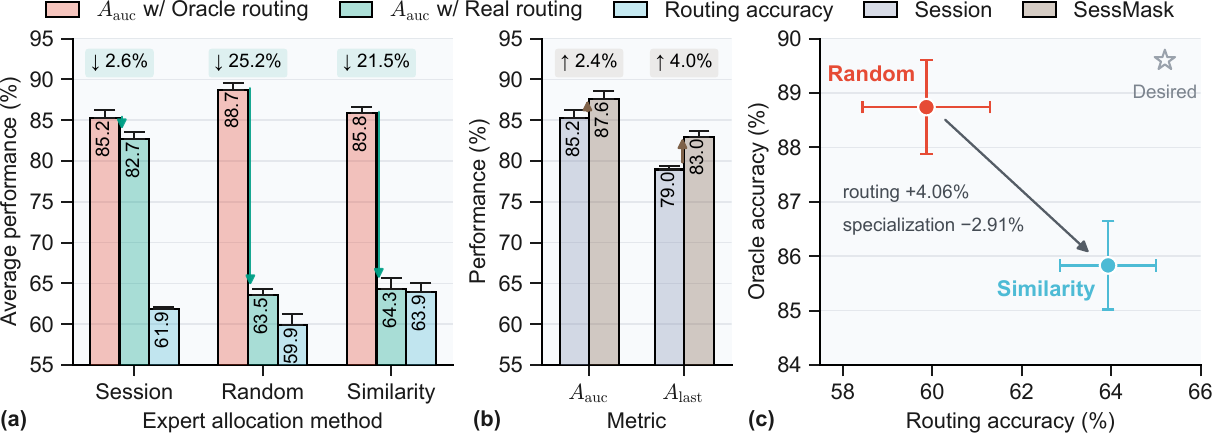}
    \caption{\textbf{Empirical analysis of expert allocation and routing.} (a) Class-specialized Random and Similarity experts attain strong oracle performance but suffer substantial degradation under real routing, whereas the smaller gap of Session results from overlapping expert competencies rather than accurate routing. (b) Masking non-main updates improves both $A_{\rm auc}$ and $A_{\rm last}$, showing that blurry sessions contaminate expert specialization. (c) Compared with Random, Similarity improves routing accuracy but reduces oracle performance, revealing a routability-specialization trade-off.}
    \label{fig:findings}
    \phantomsubcaption\label{fig:findings-a}
    \phantomsubcaption\label{fig:findings-b}
    \phantomsubcaption\label{fig:findings-c}
    \vspace{-0.2cm}
\end{figure}

\myPara{Diagnostic Protocol.} 
\cref{fig:findings} compares three expert allocations under the identical setting. \emph{Session} assigns experts by arrival session, \emph{Random} persistently distributes classes among balanced experts, and \emph{Similarity} persistently groups similar classes. \emph{Oracle routing} selects the prescribed expert using ground-truth ownership, whereas \emph{real routing} infers it from the input. Accordingly, oracle performance measures specialization, routing accuracy measures retrievability, and real-routed performance measures their combined effect.

\myPara{Finding 1: A Gap Emerges between Oracle and Learned Routing.} As shown in \cref{fig:findings-a}, Random and Similarity achieve strong oracle performance but drop by $25.2\%$ and $21.5\%$ under learned routing, respectively. Their routing accuracy remains below $64\%$, suggesting that imperfect retrieval contributes to this loss. However, Session exhibits a much smaller gap despite similarly limited routing accuracy, indicating that routing accuracy alone cannot explain the resulting performance. This discrepancy motivates us to examine how expert allocation affects both specialist competence and sensitivity to routing errors.

\myPara{Finding 2: Session Allocation Contaminates Experts.} Under GCL, recurring classes update multiple temporal experts, while non-main samples contaminate the expert associated with their arrival session. SessMask blocks these non-main local updates without changing the stream or session allocation. As shown in \cref{fig:findings-b}, it improves oracle $A_{\rm auc}$ by 2.4\% and $A_{\rm last}$ by 4.0\%. The small gap of Session therefore arises partly from overlapping expert competencies, but this overlap compromises specialization. Sessions indicate when knowledge arrives, not where it should be learned.

\myPara{Finding 3: Similarity Improves Routability but Weakens Specialization.} As shown in \cref{fig:findings-c}, Similarity improves routing accuracy over Random by 4.06\% but reduces oracle accuracy by 2.91\%. Similar classes provide coherent evidence for expert identification, yet form strong hard negatives that hinder within-expert discrimination. Random groups exhibit the opposite behavior: they are harder to route but easier to specialize. Expert composition therefore induces an intrinsic \textit{routability--specialization trade-off}.

\myPara{Principles for Class-to-Expert Allocation.}
The findings suggest organizing experts by class rather than temporal arrival.
Each class should have a persistent owner expert, so its samples update that specialist across sessions.
This ensures a consistent sample-to-expert write path and prevents recurring class knowledge from being scattered across temporal experts.
Because classes may share an expert, their composition must support reliable retrieval and effective specialization.
Each expert set should preserve sufficient cross-modal coherence to remain identifiable from inputs, while strongly competing classes should be separated to maintain learnable within-expert decision boundaries.
These principles motivate a persistent, capacity-constrained class-to-expert partition that coordinates where samples are learned with how that knowledge is retrieved.
The next section introduces MOSAIC as a causal online realization of this objective.

\section{Our MOSAIC Method}
\label{sec:method}

\begin{figure}
    \centering
    \includegraphics[width=\linewidth,clip,trim=210 90 250 70]{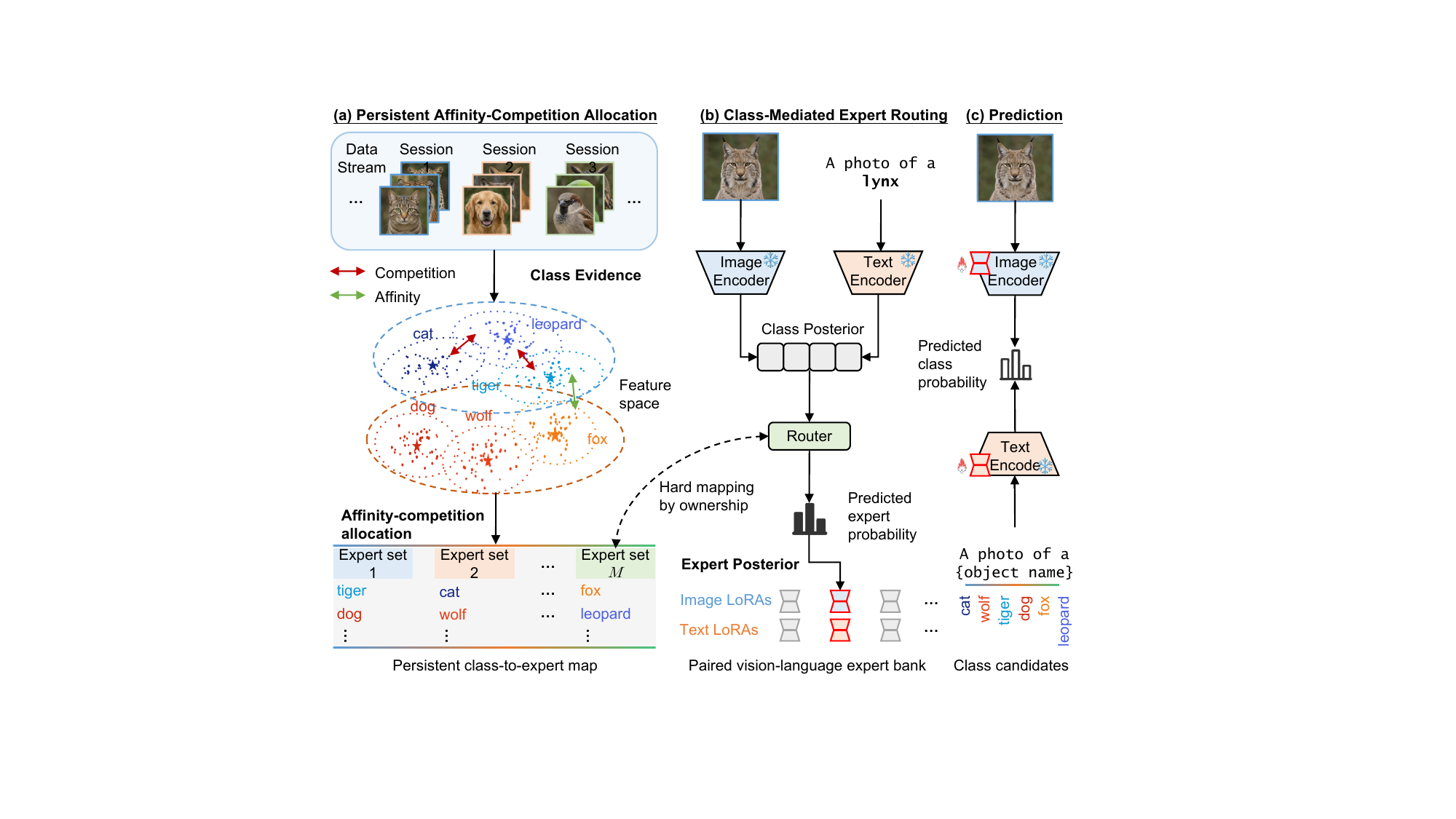}
    \caption{\textbf{Overview of MOSAIC.} (a) Persistent affinity-competition groups classes into stable ownership sets, sharing routing evidence while separating strongly competing classes. (b) Class-mediated routing fuses complementary feature, visual, and semantic cues to estimate class evidence, selects the most likely routing class, and deterministically retrieves its expert via the persistent class-to-expert map. (c) The selected expert adapts both CLIP encoders and predicts over all exposed classes, so the same ownership map jointly coordinates expert organization, specialization, and retrieval.}
    \label{fig:framework}
\end{figure}

As shown in \cref{fig:framework}, MOSAIC uses the planned class-exposure
schedule to build causal class statistics and assign persistent owners.
Expert adaptation starts with paired warm LoRA and switches to
owner-local updates once the shared basis is frozen. At each session
boundary, MOSAIC commits remaining exposed classes and fits a fresh
Router on cumulative frozen features. At inference, the Router predicts
a routing class from FVS evidence, retrieves its owner through the
map, and uses that expert to classify over all exposed
classes without task or session identities. The supplementary material
details training and evaluation procedures.

\subsection{Persistent Affinity-Competition Allocation}
\label{subsec:class_organization}

\myPara{Class-Level Allocation Evidence.}
For each exposed class $c$, MOSAIC maintains a compact visual
distribution $\mathcal N_c$, a mean frozen-CLIP response profile
$\mathbf s_c$, and a frozen text prototype
$\mathbf u_c=\operatorname{norm}\!\left(f_t^0(p_c)\right)$.
They characterize complementary visual, predictive, and semantic
relations between classes for persistent allocation. The first two summaries are updated online,
while the text prototype remains fixed.

For classes $c_i$ and $c_j$, we define their affinity as
\begin{equation}
    a_{ij}
    =
    \beta_{\mathrm v} A_{ij}^{\mathrm v}
    +
    \beta_{\mathrm r} A_{ij}^{\mathrm r}
    +
    \beta_{\mathrm s} A_{ij}^{\mathrm s},
    \label{eq:class_affinity}
\end{equation}

where $A_{ij}^{\mathrm v}$ is the Bhattacharyya overlap between
diagonal Gaussians with regularized coordinate variances, and
$A_{ij}^{\mathrm r}$ and $A_{ij}^{\mathrm s}$ are shifted cosine
similarities of response profiles and text prototypes, respectively.
We use $(\beta_{\mathrm v},\beta_{\mathrm r},\beta_{\mathrm s})
=(0.4,0.4,0.2)$ in the formal experiments.

Affinity alone may nevertheless group classes that are difficult to
discriminate. We therefore define their inter-class competition by
bidirectional frozen-CLIP confusion:
\begin{equation}
    \chi_{ij}
    =
    \frac{1}{2}
    \left[
        \mathbf s_i(j)
        +
        \mathbf s_j(i)
    \right],
    \label{eq:class_competition}
\end{equation}

where $\mathbf s_i(j)$ is the mean response to class $c_j$ for
images of class $c_i$. Frozen CLIP computes the softmax over the
currently exposed classes. We place probabilities
in fixed class coordinates, with zeros for unexposed classes, before
updating the running mean. Affinity supports co-location, whereas
competition provides evidence for separation.

\myPara{Online Persistent Allocation.}
When a class $c$ becomes eligible for commitment, MOSAIC
separately percentile-ranks its affinity and competition against
previously committed classes and scores each non-full expert
by the mean ranks over its owned classes and a load penalty:
\begin{equation}
    \begin{aligned}
    \Phi_n(c,e)
    ={}&
    \alpha \bar R_a(c,e)
    -(1-\alpha)\bar R_\chi(c,e)
    \\[-2pt]
    &\quad
    -\eta_{\mathrm{load}}
    \frac{\lvert\mathcal C_e(g_{n-1})\rvert}{K},
    \\[2pt]
    g_n(c)
    ={}&
    \operatorname*{arg\,max}_{\substack{
    e\in[M]\\
    \lvert\mathcal C_e(g_{n-1})\rvert<K
    }}
    \Phi_n(c,e).
    \end{aligned}
\label{eq:online_class_allocation}
\end{equation}

Here, $\bar R_a(c,e)$ and $\bar R_\chi(c,e)$ average the affinity
and competition percentile ranks over classes owned by $e$.
The two ranks are computed separately across all previously
committed classes. The coefficient $\alpha$ balances these terms
and is set to $0.25$ in the formal experiments. The load penalty
$\eta_{\mathrm{load}}$ accounts for normalized class load, and
$K$ is the maximum number of classes per expert. The first $M$
committed classes seed distinct experts, after which only non-full
experts are scored. Each class keeps its assigned owner. A class
normally commits after its fifth eligible observation, and any
exposed class still uncommitted is assigned at session end.

\subsection{Paired Class-Owner Experts}
\label{subsec:paired_experts}

\myPara{Early-Frozen Basis.}
CLIP recognition relies on the aligned geometry between image
representations and text prototypes, whereas continually updating a
single shared adapter may propagate interference across the evolving
stream. MOSAIC therefore first learns paired vision--language LoRA
factors during an early warm phase and then converts them into a
frozen shared basis with persistent owner-local factors.

For modality $m\in\{\mathrm v,\mathrm t\}$, layer $\ell$, and expert
$e$, the post-transition weight is
\begin{equation}
    \begin{aligned}
    \widetilde{\mathbf W}_{\ell,e}^{m}
    = \mathbf W_{\ell,0}^{m}
    + \mathbf B_{\ell,e}^{m}\mathbf A_{\ell,\mathrm{sh}}^{m}, 
    \,\,\,\,\, \nabla \mathbf A_{\ell,\mathrm{sh}}^{m} = 0,
    \end{aligned}
    \label{eq:expert_parameterization}
\end{equation}
where $\mathbf W_{\ell,0}^{m}$ is the frozen pretrained weight,
$\mathbf A_{\ell,\mathrm{sh}}^{m}$ is shared across experts, and
$\mathbf B_{\ell,e}^{m}$ is specific to owner expert $e$.
Before the transition, eligible samples jointly train the paired warm
LoRA factors. When the maturity criterion is met, a thin SVD of each
warm $\mathbf A$ factor yields the frozen shared basis. The corresponding
$\mathbf B$ factors are reparameterized to preserve the warm update and
initialize the owner-local factors.

\myPara{Ownership-Gated Paired Adaptation.}
After the EFB transition, an observation with an assigned owner can
serve as an anchor for that owner's paired vision and text update.
An eligible observation still awaiting commitment updates class
statistics and can appear as a detached negative in the batch.
Let $f_{\mathrm v}^{e}(x)$ and $f_{\mathrm t}^{e}(p_c)$ denote the
normalized image and text representations produced by expert $e$ of each adapted projection.

\begin{equation}
    \rho_e(c\mid x)
    =
    \gamma\,
    f_{\mathrm v}^{e}(x)^\top
    f_{\mathrm t}^{e}(p_c),
    \label{eq:expert_matching_score}
\end{equation}
where $\gamma$ is CLIP's logit scale.
During this owner-local phase, the two modality branches may use
different learning rates for modality-specific adaptation, with
$\eta_{\mathrm t}=r_{\mathrm{text}}\eta_{\mathrm v}$.

During training, let $\mathcal I_e$ index the minibatch anchors
assigned to expert $e$. We form the pair-logit matrix
$S_{ij}=\gamma\,\mathbf v_i^\top\mathbf t_j$, where $\mathbf v_i$
represents image $i$ and $\mathbf t_j$ represents the prompt for the
label of sample $j$. For each owner, we apply the symmetric CLIP pair
loss on its anchor rows:
\begin{equation}
    \mathcal L_{\mathrm{exp}}^{e}
    =
    \tfrac12\left[
        \operatorname{CE}_{\mathcal I_e}(S)
        +
        \operatorname{CE}_{\mathcal I_e}(S^\top)
    \right].
    \label{eq:owner_expert_learning}
\end{equation}
Here $\operatorname{CE}_{\mathcal I_e}$ averages cross-entropy over
the selected rows with diagonal targets and all eligible minibatch
pairs in the comparison pool. For an owner update, the active image
anchors and owner-specific text embeddings carry gradients. The
remaining embeddings are detached. Thus, separating strongly
competing classes assigns their positive updates to different local
factors while retaining cross-owner negatives.

\subsection{Class-Mediated Expert Routing}
\label{subsec:class_mediated_routing}

\myPara{FVS Routing Evidence.}
Rather than predicting an expert index directly, MOSAIC reasons over
the exposed class space using complementary frozen-state, visual-spectrum,
and semantic-spectrum (FVS) evidence. For an input $x$,
$\mathbf h_n^{F}(x)$ encodes its frozen visual representation, while
$\mathbf h_n^{V}(x)$ and $\mathbf h_n^{S}(x)$ measure its similarity
to the visual and textual prototypes of exposed classes, respectively.
A shared router representation is computed as
\begin{equation}
    \mathbf z_n^{R}(x)
    =
    T_{\theta}
    \left(
        \left[
            \mathbf h_n^{F}(x);
            \mathbf h_n^{V}(x);
            \mathbf h_n^{S}(x)
        \right]
    \right),
    \label{eq:fvs_routing_representation}
\end{equation}
and the class head produces routing logits
$\mathbf r_n(x)=\mathbf W_{\mathrm{cls}}\mathbf z_n^{R}(x)
+\mathbf b_{\mathrm{cls}}$.
The corresponding posterior is
\begin{equation}
    q_n(c\mid x)
    =
    \frac{\exp(r_{n,c}(x))}
    {\sum_{j\in\mathcal C_n}\exp(r_{n,j}(x))},
    \quad c\in\mathcal C_n.
    \label{eq:class_routing_posterior}
\end{equation}
This posterior provides a class-structured intermediate for expert
retrieval rather than the final classification output.

\myPara{Joint Class-Owner Supervision.}
The router is trained to preserve fine-grained class evidence while
remaining aligned with the persistent ownership structure.
From the shared representation $\mathbf z_n^{R}(x)$, an owner head
produces
\begin{equation}
    \mathbf o_n(x)
    =
    \mathbf W_{\mathrm{own}}
    \mathbf z_n^{R}(x)
    +
    \mathbf b_{\mathrm{own}},
    \label{eq:owner_routing_logits}
\end{equation}
while the class head produces the routing logits
$\mathbf r_n(x)$ defined above.
Given a sample $(x,y)$, the router is optimized by
\begin{equation}
    \mathcal L_{\mathrm{router}}
    =
    \operatorname{CE}
    \left(
        \mathbf o_n(x), g_n(y)
    \right)
    +
    \lambda_{\mathrm{cls}}
    \operatorname{CE}
    \left(
        \mathbf r_n(x), y
    \right),
    \label{eq:router_loss}
\end{equation}
where the owner loss aligns the shared representation with persistent
expert ownership, while the class loss preserves fine-grained class
evidence. The owner head is used only for supervision; expert retrieval
at inference relies on the class head and the persistent ownership map.

\myPara{Hard Class-to-Expert Retrieval.}
At inference, MOSAIC predicts an intermediate routing class:
\begin{equation}
    \widehat c_{\mathrm r}
    =
    \arg\max_{c\in\mathcal C_n}
    q_n(c\mid x),
    \label{eq:routing_class_prediction}
\end{equation}
and deterministically retrieves its persistent owner through
\begin{equation}
    \widehat e
    =
    g_n(\widehat c_{\mathrm r}).
    \label{eq:hard_expert_retrieval}
\end{equation}
The retrieved paired expert then performs the final prediction over the
complete exposed class space:
\begin{equation}
    \widehat y
    =
    \arg\max_{c\in\mathcal C_n}
    \rho_{\widehat e}(c\mid x).
    \label{eq:routed_final_prediction}
\end{equation}
Thus, $\widehat c_{\mathrm r}$ is used only for retrieval, while
$\widehat y$ is produced by the selected specialist. Reusing the
persistent ownership map keeps retrieval class-grounded and avoids
direct image-to-expert prediction at inference. No task identity,
expert mixture, or oracle reranking is required.

\section{Experiments}

\providecommand{\meanstd}[2]{#1{\scriptsize \,$\pm$\,#2}}
\providecommand{\bestmeanstd}[2]{\textbf{#1}{\scriptsize \,$\pm$\,#2}}
\providecommand{\secondmeanstd}[2]{\underline{#1}{\scriptsize \,$\pm$\,#2}}

\begin{table*}[t]
    \centering
    \caption{
        Overall performance under the Si-Blurry GCL protocol on CIFAR-100
        and ImageNet-R.
        Results are reported as mean $\pm$ standard deviation over five random seeds.
        Higher values are better for $A_{\rm last}$, $A_{\rm auc}$, and BWT,
        whereas lower values are better for forgetting.
        The best and second-best mean results are marked in \textbf{bold}
        and \underline{underline}, respectively.
    }
    \label{tab:main_results_si_blurry}

    \setlength{\tabcolsep}{3pt}

    \resizebox{\textwidth}{!}{
        \begin{tabular}{lrrrrrrrr}
            \toprule
            \multirow{2.5}{*}{\textbf{Method}}
            &
            \multicolumn{4}{c}{\textbf{CIFAR-100}}
            &
            \multicolumn{4}{c}{\textbf{ImageNet-R}}
            \\
            \cmidrule(lr){2-5}
            \cmidrule(lr){6-9}
            &
            $A_{\rm last}~(\uparrow)$
            &
            $A_{\rm auc}~(\uparrow)$
            &
            $\mathrm{Forget}~(\downarrow)$
            &
            $\mathrm{BWT}~(\uparrow)$
            &
            $A_{\rm last}~(\uparrow)$
            &
            $A_{\rm auc}~(\uparrow)$
            &
            $\mathrm{Forget}~(\downarrow)$
            &
            $\mathrm{BWT}~(\uparrow)$
            \\
            \midrule

            Seq FFT
            &
            \meanstd{73.38}{1.51}
            &
            \meanstd{79.96}{0.68}
            &
            \meanstd{21.12}{2.22}
            &
            \meanstd{$-$19.85}{2.30}
            &
            \meanstd{72.74}{0.76}
            &
            \meanstd{80.45}{0.58}
            &
            \meanstd{17.90}{1.29}
            &
            \meanstd{$-$15.89}{1.43}
            \\

            EWC \cite{james2017ewc}
            &
            \meanstd{71.82}{2.01}
            &
            \meanstd{79.75}{0.73}
            &
            \meanstd{22.98}{2.60}
            &
            \meanstd{$-$21.95}{2.46}
            &
            \meanstd{69.17}{0.44}
            &
            \meanstd{76.93}{0.45}
            &
            \meanstd{19.94}{1.05}
            &
            \meanstd{$-$16.95}{1.20}
            \\

            LwF \cite{li2017learning}
            &
            \meanstd{64.51}{0.69}
            &
            \meanstd{74.63}{0.90}
            &
            \meanstd{35.15}{0.73}
            &
            \meanstd{$-$35.02}{0.80}
            &
            \meanstd{60.11}{1.27}
            &
            \meanstd{73.96}{0.65}
            &
            \meanstd{37.46}{1.98}
            &
            \meanstd{$-$36.26}{1.86}
            \\

            DualPrompt \cite{wang2022dualprompt}
            &
            \meanstd{65.83}{0.19}
            &
            \meanstd{71.19}{1.01}
            &
            \bestmeanstd{7.12}{1.05}
            &
            \bestmeanstd{$-$6.02}{1.19}
            &
            \meanstd{66.56}{0.11}
            &
            \meanstd{73.37}{0.77}
            &
            \meanstd{7.98}{0.15}
            &
            \meanstd{$-$7.36}{0.19}
            \\

            CODA-Prompt \cite{smith2023coda}
            &
            \meanstd{66.79}{0.08}
            &
            \meanstd{74.34}{0.92}
            &
            \secondmeanstd{8.72}{1.19}
            &
            \meanstd{$-$8.60}{1.20}
            &
            \meanstd{71.68}{0.00}
            &
            \meanstd{79.32}{0.90}
            &
            \meanstd{8.00}{0.36}
            &
            \meanstd{$-$8.00}{0.36}
            \\

            MG-CLIP \cite{huang2025mind}
            &
            \secondmeanstd{77.54}{0.36}
            &
            \secondmeanstd{81.35}{0.46}
            &
            \meanstd{10.48}{0.54}
            &
            \secondmeanstd{$-$6.64}{0.46}
            &
            \meanstd{72.67}{1.83}
            &
            \meanstd{78.37}{0.68}
            &
            \meanstd{10.91}{1.07}
            &
            \secondmeanstd{$-$5.66}{1.19}
            \\

            MoE-Adapters \cite{yu2024moeadapters}
            &
            \meanstd{63.38}{2.44}
            &
            \meanstd{74.63}{0.67}
            &
            \meanstd{36.02}{2.22}
            &
            \meanstd{$-$35.75}{2.08}
            &
            \meanstd{67.90}{1.37}
            &
            \meanstd{78.72}{0.64}
            &
            \meanstd{31.08}{0.98}
            &
            \meanstd{$-$29.40}{1.38}
            \\

            CLAP4CLIP \cite{jha2024clap4clip}
            &
            \meanstd{68.24}{0.06}
            &
            \meanstd{75.92}{1.16}
            &
            \meanstd{9.07}{0.74}
            &
            \meanstd{$-$8.79}{0.78}
            &
            \secondmeanstd{77.01}{0.11}
            &
            \secondmeanstd{83.11}{0.42}
            &
            \bestmeanstd{7.29}{0.41}
            &
            \meanstd{$-$6.98}{0.45}
            \\

            Online-LoRA \cite{wei2025onlinelora}
            &
            \meanstd{73.38}{1.62}
            &
            \meanstd{80.12}{0.94}
            &
            \meanstd{15.06}{1.27}
            &
            \meanstd{$-$13.96}{1.17}
            &
            \meanstd{76.70}{1.02}
            &
            \meanstd{81.70}{0.36}
            &
            \meanstd{9.39}{1.65}
            &
            \meanstd{$-$6.88}{2.35}
            \\

            FlyPrompt \cite{yan2026flyprompt}
            &
            \meanstd{74.28}{0.38}
            &
            \meanstd{81.15}{0.91}
            &
            \meanstd{11.48}{1.21}
            &
            \meanstd{$-$10.25}{1.36}
            &
            \meanstd{71.09}{0.76}
            &
            \meanstd{77.18}{0.83}
            &
            \meanstd{8.85}{1.11}
            &
            \bestmeanstd{$-$2.38}{0.97}
            \\

            \textbf{MOSAIC (Ours)}
            &
            \bestmeanstd{79.79}{0.42}
            &
            \bestmeanstd{85.59}{0.34}
            &
            \meanstd{8.82}{1.19}
            &
            \meanstd{$-$8.21}{1.14}
            &
            \bestmeanstd{80.04}{0.43}
            &
            \bestmeanstd{84.44}{0.48}
            &
            \secondmeanstd{7.75}{0.50}
            &
            \meanstd{$-$5.86}{0.62}
            \\

            \bottomrule
        \end{tabular}
    }
\end{table*}

\subsection{Experimental Setting}

\myPara{Datasets.}
We evaluate MOSAIC on CIFAR-100~\cite{krizhevsky2009learning},
containing 100 classes with 50,000 training and 10,000 test images,
and ImageNet-R~\cite{hendrycks2021many}, containing 30,000 artistic
renditions from 200 ImageNet classes. Following the Si-Blurry
protocol~\cite{moon2023siblurry}, we construct ten-session streams
with equal numbers of disjoint and blurry classes and redistribute
50\% of blurry-class samples across sessions. Training uses the planned
class-exposure schedule to mask pre-exposure arrivals from supervised
expert updates. At session boundaries, the remaining exposed classes
are committed and a fresh Router is fitted on cumulative frozen FIT
features, with checkpoint selection on VAL. We evaluate each matched
session-end state over all exposed classes without a task or session ID.

\myPara{Evaluation Metrics.} 
We evaluate expert specialization, retrievability, end-to-end performance,
and continual retention.
For a test sample $(x,y)$, oracle routing activates the ground-truth owner
$g_n(y)$, so oracle-routed accuracy measures specialist competence.
Learned routing instead selects an expert $\hat{e}(x)$ solely from the input;
routing accuracy measures how often $\hat{e}(x)=g_n(y)$, while
learned-routed accuracy reflects the combined effect of specialization and
retrieval.
For continual evaluation, $A_{\rm auc}$ aggregates session-end accuracy over cumulative stream progress using the trapezoidal rule,
whereas $A_{\rm last}$ reports accuracy after the final session.
We additionally report standard forgetting (Forget) and backward transfer
(BWT); lower Forget and higher BWT indicate better retention of previously
learned knowledge.

\myPara{Implementation Details.} 
rank $8$ on ImageNet-R. Expert adaptation uses a single pass through
the stream. The paired warm LoRA factors are converted into a frozen
shared basis and owner-local factors once $30$ CIFAR-100 classes
($60$ ImageNet-R classes) have each accumulated eight eligible
observations. After freezing, only observations with an assigned owner
serve as anchors for owner-local updates.
Unless otherwise specified, we use $M=20$ experts and set the per-expert class capacity according to the
number of dataset classes: $K=5$ for CIFAR-100 and $K=10$ for ImageNet-R. 
The Router estimates class evidence from frozen visual
states and visual and semantic similarity spectra over the
exposed classes. At each session boundary, a fresh two-head
Router is fitted to the accumulated frozen routing evidence
using joint class--owner supervision
($\lambda_{\mathrm{cls}}=4$), with model selection based on
validation owner loss. At inference, the class head predicts
the Top-1 routing class, whose persistent owner selects the
single paired expert for final classification.
We use five seeds for main results and three for ablations and hyperparameter sensitivity analyses.

\subsection{Experimental Results}

In \cref{tab:main_results_si_blurry}, MOSAIC achieves the highest mean
$A_{\mathrm{last}}$ and $A_{\mathrm{auc}}$ among the compared systems on
both benchmarks: $79.79\%$/$85.59\%$ on CIFAR-100 and
$80.04\%$/$84.44\%$ on ImageNet-R. The final accuracy gains over the
strongest baseline on each dataset are $2.25$ and $3.03$ percentage
points, respectively. MOSAIC also achieves competitive Forget and BWT
results. These metrics summarize changes relative to earlier
performance and complement absolute accuracy. The table compares
complete systems, with resource requirements reported in the
supplementary material.

\providecommand{\meanstd}[2]{#1{\scriptsize \,$\pm$\,#2}}
\providecommand{\bestmeanstd}[2]{\textbf{#1}{\scriptsize \,$\pm$\,#2}}
\providecommand{\secondmeanstd}[2]{\underline{#1}{\scriptsize \,$\pm$\,#2}}

\begin{table}[t]
    \centering
    \caption{
        Affinity--competition trade-off within the MOSAIC allocation
        family. All variants differ only in $\alpha$.
        $R_{\rm auc}$ is the stream-progress AUC of owner-routing accuracy,
        while $O_{\rm auc}$ and $E_{\rm auc}$ are the corresponding
        continual accuracy AUCs under oracle and real routing, respectively.
        Results are mean $\pm$ standard deviation over three random seeds.
        Higher values indicate better performance for all three metrics.
    }
    \label{tab:affinity_competition_tradeoff}

    \footnotesize
    \begingroup
    \setlength{\tabcolsep}{1.5pt}
    \renewcommand{\arraystretch}{1.08}

    \begin{tabular*}{\columnwidth}{
        @{\extracolsep{\fill}}lccc@{}
    }
        \toprule
        \textbf{\scriptsize Allocation}
        &
        $R_{\rm auc}$ ($\uparrow$)
        &
        $O_{\rm auc}$ ($\uparrow$)
        &
        $E_{\rm auc}$ ($\uparrow$)
        \\
        \midrule

        \multicolumn{4}{c}{\emph{CIFAR-100}}
        \\
        \midrule

        {\scriptsize Competition ($\alpha=0$)}
        &
        \meanstd{87.09}{0.55}
        &
        \bestmeanstd{92.78}{0.89}
        &
        \secondmeanstd{85.70}{0.43}
        \\

        {\scriptsize \textbf{Joint} ($\alpha^\star=0.25$)}
        &
        \secondmeanstd{87.13}{0.56}
        &
        \secondmeanstd{92.72}{1.00}
        &
        \bestmeanstd{85.75}{0.11}
        \\

        {\scriptsize Affinity ($\alpha=1$)}
        &
        \bestmeanstd{89.91}{0.71}
        &
        \meanstd{88.40}{0.61}
        &
        \meanstd{83.52}{0.21}
        \\

        \midrule
        \multicolumn{4}{c}{\emph{ImageNet-R}}
        \\
        \midrule

        {\scriptsize Competition ($\alpha=0$)}
        &
        \meanstd{86.27}{0.47}
        &
        \secondmeanstd{86.48}{0.35}
        &
        \secondmeanstd{84.26}{0.42}
        \\

        {\scriptsize \textbf{Joint} ($\alpha^\star=0.25$)}
        &
        \secondmeanstd{86.46}{0.43}
        &
        \bestmeanstd{86.94}{0.47}
        &
        \bestmeanstd{84.65}{0.51}
        \\

        {\scriptsize Affinity ($\alpha=1$)}
        &
        \bestmeanstd{88.80}{0.58}
        &
        \meanstd{86.35}{0.20}
        &
        \meanstd{83.98}{0.28}
        \\

        \bottomrule
    \end{tabular*}

    \endgroup
\end{table}

\myPara{Affinity--Competition Trade-off.}
As shown in \cref{tab:affinity_competition_tradeoff}, affinity-only
allocation consistently achieves higher owner-routing accuracy than
competition-only allocation, but lower oracle-routed and real-routed
accuracy. This ordering indicates that affinity mainly improves expert
retrievability, whereas competition more directly facilitates within-expert
discrimination. The endpoint comparison therefore directly reproduces
the routability--specialization tension identified in our empirical
analysis within a controlled allocation family, with all other
components fixed. The joint configuration
($\alpha^\star=0.25$) achieves the highest mean real-routed accuracy on
both datasets. It closely matches the competition-only endpoint in
owner-routing and oracle-routed accuracy on CIFAR-100, while improving
both metrics over competition-only allocation on ImageNet-R. These
results show that affinity and competition regulate complementary
aspects of expert organization through distinct mechanisms, and that their joint use yields the
strongest end-to-end operating point.

\subsection{Ablation Study}

\begin{table}[t]
\centering
\caption{
Ablation results of MOSAIC on ImageNet-R.
The Full Model reports stream-progress AUC. Other entries in the
accuracy column and its relative changes use mean session accuracy
averaged over the same three stream seeds.
}
\label{tab:unified_ablation_imagenetr}

\footnotesize
\setlength{\tabcolsep}{2pt}
\renewcommand{\arraystretch}{1.10}
\resizebox{\linewidth}{!}{
\begin{tabular}{@{}lcccc@{}}
\toprule
\textbf{Variant}
& $A_{\mathrm{last}}~(\uparrow)$
& $\Delta A_{\mathrm{last}}$ (\%)
& Accuracy ($\uparrow$)
& $\Delta$ Accuracy (\%) \\
\midrule

Full Model
& \meanstd{80.267}{0.337}
& --
& \meanstd{84.647}{0.507}
& -- \\
\midrule

\multicolumn{5}{c}{\textit{Persistent Allocation}}\\
\midrule

Session
& \meanstd{76.556}{0.522}
& 4.62
& \meanstd{82.707}{0.484}
& 2.40 \\
Similarity
& \meanstd{79.128}{0.177}
& 1.42
& \meanstd{84.083}{0.264}
& 0.77 \\
Random
& \meanstd{79.889}{0.548}
& 0.47
& \meanstd{84.360}{0.441}
& 0.44 \\

\midrule

\multicolumn{5}{c}{\textit{Paired Experts}}\\
\midrule

w/o EFB
& \meanstd{77.628}{0.526}
& 3.29
& \meanstd{82.045}{0.795}
& 3.18 \\
Unfrozen EFB
& \meanstd{64.550}{0.335}
& 19.58
& \meanstd{76.489}{0.904}
& 9.73 \\
Vision-only
& \meanstd{78.567}{0.807}
& 2.12
& \meanstd{83.791}{0.764}
& 1.12 \\
Text-only
& \meanstd{78.494}{0.599}
& 2.21
& \meanstd{83.699}{0.449}
& 1.22 \\

\midrule

\multicolumn{5}{c}{\textit{Class-mediated Routing}}\\
\midrule

w/o $F$ ($V{+}S$)
& \meanstd{79.761}{0.473}
& 0.63
& \meanstd{84.397}{0.546}
& 0.40 \\
Expert Router
& \meanstd{79.067}{0.433}
& 1.49
& \meanstd{84.079}{0.529}
& 0.78 \\
Expert-only supervision
& \meanstd{79.489}{0.340}
& 0.97
& \meanstd{84.246}{0.499}
& 0.58 \\
Class-only supervision
& \meanstd{76.350}{0.493}
& 4.88
& \meanstd{82.605}{0.716}
& 2.52 \\

\bottomrule
\end{tabular}
}
\end{table}

\myPara{Effect of Persistent Affinity-Competition Allocation.}
In \cref{tab:unified_ablation_imagenetr}, the Full Model improves
final accuracy over Session, Similarity, and Random allocation by
$3.71$, $1.14$, and $0.38$ percentage points, respectively. The gap
to Random measures the effect of the allocation rule within a fixed
ownership framework. The separate capacity-matched Session control
is reported in the supplementary material.

\myPara{Effect of Paired Class-Owner Experts.}
On ImageNet-R, removing the Early-Frozen Basis reduces final
accuracy by $2.64$ percentage points, and continuing to update
the basis reduces it by $15.72$ points. Either single-modality
variant also yields lower final accuracy than paired adaptation.
These results support the use of a frozen shared basis and paired
vision--language updates under this protocol.

\myPara{Effect of Class-Mediated Expert Routing.}
With the same ImageNet-R ablation protocol, removing frozen-state
evidence lowers final accuracy, and direct expert-index routing
reduces it by $1.20$ percentage points. Joint class--owner
supervision also attains higher final accuracy than either
supervision signal alone on the matched streams.

In a separate three-seed CIFAR-100 diagnostic, using the Router's
class head for classification outperforms the complete hard-routed
system on seen classes. An offline ensemble of CIFAR-100-trained
experts improves zero-shot accuracy over frozen CLIP on unseen
target datasets. The supplementary material reports both comparisons.

\begin{figure}
    \centering
    \includegraphics[width=\linewidth]{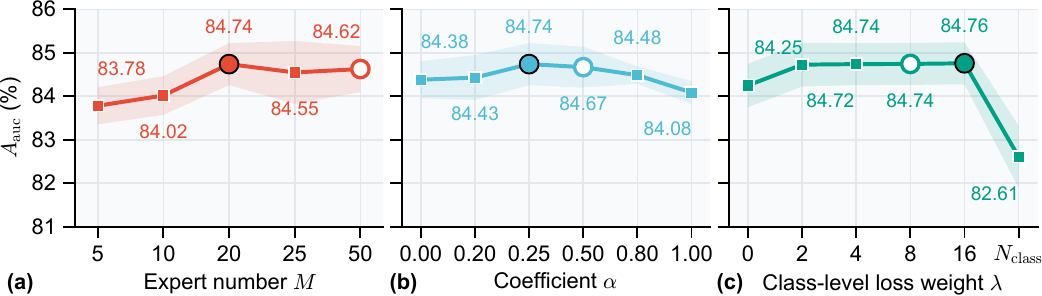}
    \caption{\textbf{Hyperparameter sensitivity} on ImageNet-R.}
    \label{fig:hyperparameter}
\end{figure}

\myPara{Hyperparameter Sensitivity.}
We analyze the sensitivity of MOSAIC to key hyperparameters. As shown in \cref{fig:hyperparameter}, MOSAIC remains stable across configurations, with moderate settings offering the best trade-offs. For the number of experts $M$, performance improves with more experts up to $M=20$, then saturates, suggesting limited benefits from additional experts due to constrained class specialization. The affinity--competition coefficient $\alpha$ follows a similar pattern: intermediate mixtures of ranked affinity and inverse competition work best, while either endpoint harms expert organization. For the class-level loss weight $\lambda$, insufficient class supervision degrades routing, whereas excessive supervision disrupts the balance between class discrimination and expert retrieval. Overall, MOSAIC is robust to hyperparameter choices within the tested range and benefits from balanced class organization and routing supervision.

\begin{figure}[t]
    \centering
    \includegraphics[width=\linewidth]{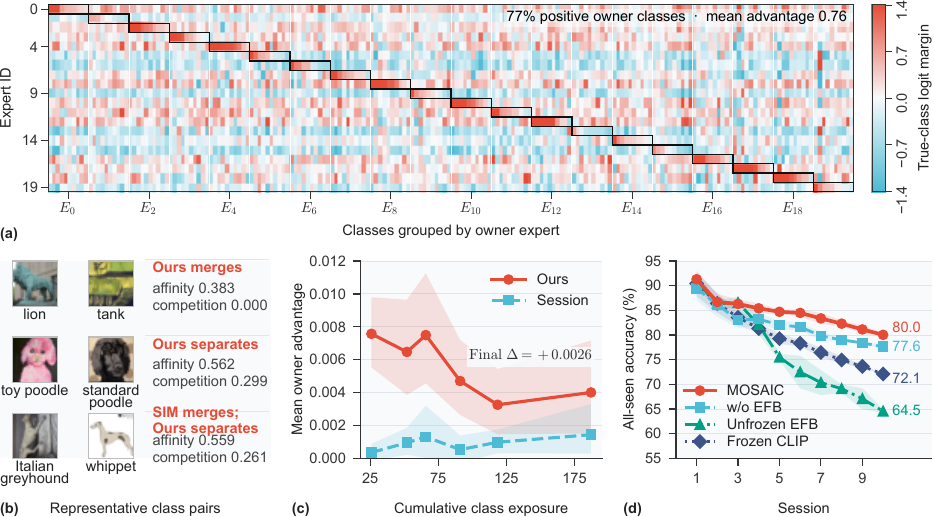}
    \caption{\textbf{Qualitative analysis on ImageNet-R.}
    (a) The learned class-to-expert assignment balances cross-modal
coherence and inter-class competition.
(b) Representative examples reveal the routability-specialization
trade-off: similar classes are not always suitable to share one expert.
(c) Owner advantage over cumulative class exposure, measuring whether
the assigned owner expert maintains a persistent specialization advantage
over other experts during continual learning.
(d) 
All-seen accuracy at each session end, averaged over five seeds
without smoothing.
}
    \label{fig:qualitative}
    \phantomsubcaption\label{fig:qualitative-a}
    \phantomsubcaption\label{fig:qualitative-b}
    \phantomsubcaption\label{fig:qualitative-c}
    \phantomsubcaption\label{fig:qualitative-d}
\end{figure}

\subsection{Qualitative Analysis of Expert Organization}
We next assess whether MOSAIC achieves the expert organization suggested by our empirical findings. Figure~\ref{fig:qualitative-a} shows that MOSAIC forms coherent yet discriminative expert groups by preserving cross-modal affinity while dispersing competing classes. \cref{fig:qualitative-b} shows the raw pairwise signals, while MOSAIC
performs allocation using their separate percentile ranks. While semantically similar classes aid routing, they can also intensify cross-modal competition within an expert. MOSAIC therefore merges classes with sufficient coherence but separates highly competing ones, improving the trade-off between expert identifiability and specialization.
\Cref{fig:qualitative-c} shows an aggregate advantage of assigned
owners over other experts as exposure grows. This comparison
characterizes owner-relative specialization across classes.
\Cref{fig:qualitative-d} tracks all-seen accuracy as the exposed
label set expands, comparing MOSAIC with variants that remove or
continually update the shared basis.
\section{Conclusion}
MOSAIC organizes paired CLIP experts through persistent class ownership
using affinity and inter-class competition. An early-frozen basis
supports online adaptation, and class-mediated routing retrieves experts
without task identity. Among the compared systems, MOSAIC achieves the
highest mean final accuracy and accuracy AUC on both Si-Blurry
benchmarks, with competitive retention.

\myPara{Limitations and Future Work.}
Class-level statistics and fixed ownership may be harder to maintain
as the label space grows. Future work will study dynamic expert
organization for evolving open-world and multimodal streams.

\noindent\begin{minipage}{\linewidth}
\section*{Acknowledgments}
This work was supported in part by the National Natural Science Foundation of China under Grant T2622023 and Grant 62406160, in part by Beijing Natural Science Foundation under Grant L247011, in part by Beijing Nova Program under Grant 202604841279, in part by Beijing Major Science and Technology Project under Grant Z251100008425003, in part by China Postdoctoral Science Foundation under Grant 2025M781489, and in part by its Postdoctoral Fellowship Program under Grant GZC20260911.
\end{minipage}

\bibliography{references}

\clearpage
\section*{Supplementary Material}

\setcounter{secnumdepth}{2}
\setcounter{section}{0}
\setcounter{figure}{0}
\setcounter{table}{0}
\renewcommand{\thesection}{S\arabic{section}}
\renewcommand{\thesubsection}{\thesection.\arabic{subsection}}
\numberwithin{equation}{section}
\renewcommand{\thefigure}{S\arabic{figure}}
\renewcommand{\thetable}{S\arabic{table}}
\renewcommand{\thealgorithm}{S\arabic{algorithm}}

\renewcommand{\myPara}[1]{%
  \par\smallskip
  \noindent\textbf{#1}\enspace
}

\section{Experimental Protocol and Reproducibility}
\label{sec:supp_protocol}

This section defines the frozen configurations, dataset roles, stream
construction, retained feature state, evaluation metrics, and
repeated-run protocol used in all formal experiments. The corresponding
model and optimization details for both benchmark streams are given in
Section~\ref{sec:supp_implementation_details}.

\subsection{Final Configuration and Development Selection}
\label{sec:supp_configuration}

\myPara{Final configuration.}
All formal runs use a frozen CLIP ViT-B/16 backbone with paired vision
and text LoRA modules inserted into the key and value projections of
all twelve Transformer blocks. The two datasets share AdamW
optimization, $M=20$ experts, a 512-dimensional Router hidden state,
$\lambda_{\mathrm{cls}}=4$, cumulative FIT optimization, cumulative
VAL checkpoint selection, and Top-1 class-mediated hard routing.
Table~\ref{tab:supp_final_configuration} lists the dataset-specific
settings used for the CIFAR-100 and ImageNet-R formal runs.

\begin{table*}[!t]
  \centering
  \caption{
    MOSAIC configurations by dataset. Both use frozen CLIP ViT-B/16,
    paired vision/text LoRA on all Transformer key/value projections,
    20 experts, AdamW, a 512-dimensional Router hidden state, and
    $\lambda_{\mathrm{cls}}=4$.
  }
  \label{tab:supp_final_configuration}
  \footnotesize
  \setlength{\tabcolsep}{0pt}
  \renewcommand{\arraystretch}{1.02}
  \begin{tabular*}{\textwidth}{
    @{\extracolsep{\fill}}
    lcc
    @{}
  }
    \toprule
    Configuration & CIFAR-100 & ImageNet-R \\
    \midrule
    LoRA rank
      & 16 & 8 \\
    Experts / class capacity $(M/K)$
      & $20/5$ & $20/10$ \\
    Allocation $(\alpha/\eta_{\mathrm{load}})$
      & $0.25/0.05$ & $0.25/0.10$ \\
    EFB maturity / observations per mature class
      & $30/8$ & $60/8$ \\
    Warm vision LR / text-to-vision LR ratio
      & $7.0{\times}10^{-4}/0.5$
      & $7.67439{\times}10^{-4}/1.5$ \\
    Owner-local vision LR / weight decay
      & $7.0{\times}10^{-4}/5.0{\times}10^{-4}$
      & $1.26946{\times}10^{-3}/2.0{\times}10^{-3}$ \\
    Router input / dropout
      & $968/0.10$ & $1168/0.20$ \\
    Router LR / batch size
      & $5.5{\times}10^{-5}/256$
      & $2.4{\times}10^{-4}/512$ \\
    Maximum epochs / patience
      & $60/5$ & $67/8$ \\
    \bottomrule
  \end{tabular*}
\end{table*}

\myPara{Pre-TEST development.}
All formal configurations were fixed before any Official TEST
evaluation. Development used seed~0 for candidate screening and seeds
$\{0,1,2\}$ for confirmation. Candidate configurations were compared
using real-routed validation accuracy AUC, while Router epochs were
selected by cumulative VAL owner cross-entropy.

The pre-TEST candidate sets were
\[
\begin{aligned}
r_{\mathrm{text}}
&\in\{0,0.1,0.25,0.5,1,1.5\},\\
\alpha
&\in\{0,0.2,0.25,0.5,0.8,1\},\\
\lambda_{\mathrm{cls}}
&\in\{0,0.5,1,2,4\}.
\end{aligned}
\]
The retained text-to-vision learning-rate ratios were
$\{0.25,0.5\}$ for CIFAR-100 and $\{1,1.5\}$ for ImageNet-R.
Although $0.25$ attained the higher CIFAR-100 validation score,
$r_{\mathrm{text}}=0.5$ was fixed before Official TEST evaluation and
was subsequently used unchanged in all confirmation and formal runs.
It is therefore reported as the frozen formal configuration rather
than as the single validation maximum.

All later sweeps over
$M\in\{5,10,20,25,50\}$, extended values of $\alpha$ and
$r_{\mathrm{text}}$, and
$\lambda_{\mathrm{cls}}\in\{0,2,4,8,16\}$
were conducted only as post-selection robustness analyses and did not
alter the configuration used for formal evaluation.

\subsection{Dataset and Stream Protocol}
\label{sec:supp_dataset_stream_details}
\label{sec:supp_datasets_preprocessing}
\label{sec:supp_data_splits}
\label{sec:supp_si_blurry_stream}
\label{sec:supp_stream_realizations}

\myPara{Dataset roles.}
CIFAR-100~\cite{krizhevsky2009learning} contains 50,000 canonical
training images and 10,000 canonical test images. The complete
canonical training split forms the expert-arrival stream and is
partitioned using a class-balanced rule into 35,000 FIT, 7,500 VAL,
and 7,500 AUDIT samples. FIT supports cumulative Router optimization,
VAL supports Router checkpoint selection, and AUDIT remains part of
the expert stream while being excluded from Router fitting. The canonical
test split serves exclusively as Official TEST for session-end evaluation
on the exposed classes.

ImageNet-R~\cite{hendrycks2021many} is partitioned by a fixed public
list into 24,000 development images and 6,000 Official TEST images.
A deterministic class-stratified 90/10 division of the development
membership produces 21,600 FIT and 2,400 VAL images. FIT supports
expert and Router optimization, whereas VAL is used only for Router
selection. Because ImageNet-R does not provide a native train--test
split, \emph{Official TEST} denotes the held-out role in this fixed
protocol for all reported ImageNet-R comparisons.

\myPara{Preprocessing and test isolation.}
Both datasets use the deterministic CLIP ViT-B/16 preprocessing
pipeline~\cite{radford2021clip}: RGB conversion, bicubic shorter-side
resize to 224 pixels, center crop to $224\times224$, conversion to
\texttt{float32}, and normalization with
\[
\begin{aligned}
\boldsymbol{\mu}
&=
(0.48145466,\;0.45782750,\;0.40821073),
\\[-1pt]
\boldsymbol{\sigma}
&=
(0.26862954,\;0.26130258,\;0.27577711).
\end{aligned}
\]
No random spatial or photometric augmentation is applied.

All data memberships are fixed before stream construction. Official
TEST is excluded from expert adaptation, class allocation, Router
fitting, validation, hyperparameter development, checkpoint selection,
normalization, prototype estimation, and calibration. Within each
formal seed, all reported methods share the same source membership,
preprocessing, class mapping, stream realization, class-exposure
schedule, session boundaries, and all-seen test membership.

\myPara{Frozen Si-Blurry stream.}
Each formal seed in $\{0,1,2,42,3407\}$ defines one deterministic
ten-session stream following the sampler mechanics of
Si-Blurry~\cite{moon2023siblurry}. A single seeded Torch generator
controls class permutation, blurry redistribution, and within-session
ordering. Half of the classes are disjoint and half are blurry, with
each class assigned one planned main session.

Let $\mathcal{B}_t$ denote the blurry main classes of session $t$ and
$\mathcal{X}_c$ the source-ordered samples of class $c$. The
redistribution parameter $m=0.5$ is applied to the complete
session-level blurry aggregate:
\begin{equation}
\begin{aligned}
\mathcal{L}_t
&=
\mathop{\Vert}_{c\in\mathcal{B}_t}
\mathcal{X}_c,
&
q_t
&=
\left\lfloor
0.5\lvert\mathcal{L}_t\rvert
\right\rfloor.
\end{aligned}
\label{eq:supp_blurry_redistribution}
\end{equation}
The first $q_t$ samples enter a shared pool, which is permuted once and
distributed without replacement across all sessions. Thus, $m=0.5$ is
applied to each session-level aggregate rather than independently to
each class.

Every source sample appears exactly once, without duplication or
omission. CIFAR-100 contains 5,000 arrivals per session, while
ImageNet-R session sizes range from 1,718 to 2,494. Class exposure
follows the planned main-session assignment:
\begin{equation}
\mathcal{C}_t
=
\bigcup_{\tau=1}^{t}
\left(
\mathcal{D}_{\tau}
\cup
\mathcal{B}_{\tau}
\right).
\label{eq:supp_exposed_classes}
\end{equation}
A blurry sample that arrives before its class is exposed advances
the stream and is excluded from supervised expert updates. Such
arrivals account for $11.23\%$ of CIFAR-100 and $11.52\%$ of
ImageNet-R stream observations in the protocol audit. For FIT or
VAL samples, frozen evidence may be retained at arrival. At the end
of session $t$, Router fitting and checkpoint selection use
cumulative FIT and VAL records, respectively, whose labels are in
$\mathcal C_t$. A retained pre-exposure record therefore becomes
eligible for the Router once its class is exposed.
Official TEST predictions are produced after each session-end Router
refit, using the matched state without a task or session ID. Each frozen
session uses one DataLoader that preserves the precomputed sample order
and retains the final partial batch (\texttt{drop\_last=false}).

\subsection{Retained Feature State and Evaluation}
\label{sec:supp_feature_memory}
\label{sec:supp_evaluation_metrics}

\myPara{Retained feature state.}
Expert adaptation processes each raw image only once and does not replay
historical raw images. At session boundaries, Router fitting instead
reuses one persistent frozen primitive for each FIT or VAL sample:
\begin{equation}
\boldsymbol{\pi}_i
=
\left(
\operatorname{id}_i,\,
y_i,\,
\sigma_i,\,
\tau_i,\,
\mathbf{h}^{F}(x_i),\,
\mathbf{v}^{0}(x_i),\,
\boldsymbol{\ell}^{0}(x_i)
\right),
\label{eq:supp_frozen_primitive}
\end{equation}
where
$\mathbf{h}^{F}(x_i)\in\mathbb{R}^{768}$ is the frozen visual state,
$\mathbf{v}^{0}(x_i)\in\mathbb{R}^{512}$ is the normalized frozen
image embedding, and
$\boldsymbol{\ell}^{0}(x_i)\in\mathbb{R}^{C}$ is the frozen
class-logit vector. No decoded image, pixel array, or raw-image tensor
is retained.

The persistent sample-level storage has complexity
\begin{equation}
\mathcal{O}
\left(
N(768+512+C)
\right),
\label{eq:supp_feature_memory_complexity}
\end{equation}
where $N$ denotes the number of retained FIT and VAL samples. The
resulting caches contain 42,500 records on CIFAR-100 and 24,000 records
on ImageNet-R, with mean serialized sizes of 236.131\,MB and
142.967\,MB, respectively.

Visual prototypes and normalization statistics are estimated only from
cumulative FIT and are then applied unchanged to FIT, VAL, and
evaluation evidence. Complete FVS tensors are reconstructed
transiently during Router fitting and released afterward. MOSAIC
therefore combines single-pass expert adaptation without raw-image replay
with cumulative Router fitting on the persistent feature cache.

\myPara{Common evaluation setting.}
After every session, all methods are evaluated on the complete
Official-TEST membership of the exposed class set $\mathcal{C}_t$.
Let $\mathcal{D}^{\mathrm{test}}_t=\{(x_i,y_i)\}_{i=1}^{n_t}$
and let $\widehat y_t(x)$ denote the deployed Top-1 prediction.
Accuracies are proportions in the definitions below and percentages
in the tables. Differences between accuracies are reported in percentage
points when comparing methods or configurations.

\begin{subequations}
\begin{align}
a_t
&=
\frac{1}{n_t}
\sum_{i=1}^{n_t}
\mathbf{1}
\left[
\widehat y_t(x_i)=y_i
\right],
\label{eq:supp_session_accuracy}
\\
A_{\mathrm{last}}
&=
a_T,
\label{eq:supp_final_accuracy}
\\
p_t
&=
\frac{N_t}{N_T},
\label{eq:supp_stream_progress}
\end{align}
\end{subequations}
Here, $N_t$ counts all stream arrivals through the end of session $t$,
and $N_T$ counts all arrivals in the complete stream.

For any session trajectory $z_{1:T}$, the normalized stream-progress
trapezoidal operator and accuracy AUC are
\begin{subequations}
\begin{align}
\mathcal{A}_{p}(z_{1:T})
&=
\frac{1}{p_T-p_1}
\sum_{t=1}^{T-1}
\frac{z_t+z_{t+1}}{2}
\left(
p_{t+1}-p_t
\right),
\label{eq:supp_stream_auc_operator}
\\
A_{\mathrm{auc}}
&=
\mathcal{A}_{p}(a_{1:T}).
\label{eq:supp_accuracy_auc}
\end{align}
\end{subequations}
No artificial session~0 is added to the trajectory.

\myPara{Mean session accuracy.}
The unweighted mean of the session-end accuracies is
$A_{\mathrm{avg}}=T^{-1}\sum_{t=1}^{T} a_t$.
For the ImageNet-R Full Model over seeds $\{0,1,2\}$,
$A_{\mathrm{avg}}$ is $84.737\pm0.482\%$ and
$A_{\mathrm{auc}}$ is $84.647\pm0.507\%$.
Both values are computed from the same archived trajectories.
The ablation table in the main paper identifies the aggregation
used for its Full Model and variant rows in its caption.

\myPara{Retention metrics.}
Let $a_{t,c}$ denote the accuracy for class $c$ at session $t$,
with zeros for classes outside the exposed set, and let $j(c)$ be
its introduction session. The evaluator averages changes over the
$n=|\mathcal C_{T-1}|$ previously exposed classes:
\begin{subequations}
\begin{align}
F_c
&=
\max_{1\leq t<T} a_{t,c}-a_{T,c},
\label{eq:supp_cohort_forgetting}
\\
\mathrm{Forget}
&=
\frac{1}{n}
\sum_{c\in\mathcal C_{T-1}} F_c,
\label{eq:supp_forgetting}
\\
\mathrm{BWT}
&=
\frac{1}{n}
\sum_{c\in\mathcal C_{T-1}}
  \left(a_{T,c}-a_{j(c),c}\right).
\label{eq:supp_bwt}
\end{align}
\end{subequations}
Forget compares each class with its best earlier accuracy, and BWT
compares it with its accuracy at introduction. We interpret both
alongside absolute accuracy.

\myPara{Owner and routing metrics.}
Let $g_t(y)$ denote the persistent owner of class $y$,
$\widehat e_t(x)$ the Router-selected expert, and
$\widehat y_t(x;e)$ the all-seen prediction produced by expert $e$.
We define
\begin{subequations}
\begin{align}
o_t
&=
\frac{1}{n_t}
\sum_{i=1}^{n_t}
\mathbf{1}
\left[
\widehat y_t(x_i;g_t(y_i))=y_i
\right],
\label{eq:supp_owner_oracle_accuracy}
\\
r_t
&=
\frac{1}{n_t}
\sum_{i=1}^{n_t}
\mathbf{1}
\left[
\widehat e_t(x_i)=g_t(y_i)
\right],
\label{eq:supp_owner_routing_accuracy}
\\
e_t
&=
\frac{1}{n_t}
\sum_{i=1}^{n_t}
\mathbf{1}
\left[
\widehat y_t(x_i;\widehat e_t(x_i))=y_i
\right].
\label{eq:supp_real_routed_accuracy}
\end{align}
\end{subequations}

For deployed MOSAIC,
\begin{subequations}
\begin{align}
a_t
&=
e_t,
&
A_{\mathrm{auc}}
&=
E_{\mathrm{auc}},
\label{eq:supp_accuracy_real_equivalence}
\\
O_{\mathrm{auc}}
&=
\mathcal{A}_{p}(o_{1:T}),
&
R_{\mathrm{auc}}
&=
\mathcal{A}_{p}(r_{1:T}),
\notag
\\
E_{\mathrm{auc}}
&=
\mathcal{A}_{p}(e_{1:T}).
\label{eq:supp_routing_auc_metrics}
\end{align}
\end{subequations}

\subsection{Repeated Runs and Execution Environment}
\label{sec:supp_environment}

\myPara{Seeds and statistical reporting.}
Main comparisons use seeds $\{0,1,2,42,3407\}$, while ablations and
sensitivity analyses use seeds $\{0,1,2\}$. Statistics are computed
from full-precision per-seed values using the arithmetic mean and
sample standard deviation with $\mathrm{ddof}=1$. Matched differences
are first computed independently within each seed and are then
aggregated. We disclose any failed or missing run explicitly when
reporting the aggregate.

\myPara{Deterministic execution and environment.}
Python, NumPy, PyTorch, and CUDA generators are initialized from the
run seed. Deterministic PyTorch and cuDNN execution are enabled,
cuDNN benchmark mode is disabled, and formal runs use FP32 with AMP
and TF32 disabled. Each run uses one GPU. Multiple GPUs are used only
to execute independent single-GPU runs concurrently across seeds.

Experiments use Ubuntu~22.04.5, Linux kernel~5.15.0-119,
Python~3.12.3, PyTorch~2.13.0 with CUDA~13.0, NVIDIA RTX~5090 GPUs
with 32\,GB memory, and an Intel Xeon Gold 6459C CPU. The released code
contains the resolved configurations, stream and preprocessing
implementations, training and evaluation entry points, metric
implementations, and table and figure generation scripts.

\section{Implementation Details}
\label{sec:supp_implementation_details}

This section specifies the executable semantics connecting
single-pass expert adaptation, persistent class ownership,
boundary-time Router fitting, and task-free deployment. Let
$\Theta^{\mathrm{exp}}_t$ denote the paired expert state after session
$t$, $g_t$ the finalized ownership map, and $R_t$ the Router selected
on cumulative VAL evidence. The matched deployment state is
\begin{equation}
\mathcal{M}_t
=
\left(
\Theta^{\mathrm{exp}}_t,\,
g_t,\,
R_t
\right).
\label{eq:supp_model_state}
\end{equation}

\begin{algorithm*}[t]
\small
\caption{End-to-End Training and Evaluation of MOSAIC}
\label{alg:supp_mosaic_pipeline}
\begin{algorithmic}[1]
\REQUIRE Single-pass adaptation stream $\{\mathcal S_t\}_{t=1}^{T}$, planned class exposure, cumulative FIT and VAL features, session-end TEST sets, frozen CLIP, and $M$ experts of capacity $K$
\ENSURE Session-end states $\{(\Theta^{\mathrm{exp}}_t,g_t,R_t)\}_{t=1}^{T}$ and predictions
\STATE Initialize causal statistics, persistent ownership $g\gets\varnothing$, and paired warm LoRA factors
\FOR{each session $t$}
  \STATE Set the exposed classes $\mathcal C_t$ from the class-exposure schedule
  \FOR{each minibatch in $\mathcal S_t$}
    \STATE Mask rows outside $\mathcal C_t$ for the statistics and expert updates
    \STATE In stream order, update frozen class statistics and commit eligible classes
    \IF{the shared basis is still trainable}
      \STATE Update paired warm LoRA using eligible anchors through the EFB trigger, or all eligible anchors if it has not fired
      \IF{the EFB trigger fires}
        \STATE Reparameterize the warm LoRA factors, freeze the shared basis, and initialize the owner-local factors
      \ENDIF
    \ENDIF
    \IF{the shared basis is frozen}
      \STATE Use assigned post-trigger anchors to update their owners with the symmetric CLIP pair loss
      \STATE Retain eligible pending observations in the class statistics and allow their detached features in the batch comparison pool
    \ENDIF
  \ENDFOR
  \STATE Commit any remaining exposed classes and snapshot $(\Theta^{\mathrm{exp}}_t,g_t)$
  \STATE Estimate visual prototypes and normalization statistics on cumulative FIT features
  \STATE Fit a fresh two-head Router $R_t$ on FIT and select its checkpoint by VAL owner cross-entropy
  \FOR{each $x$ in the session-$t$ TEST set}
    \STATE Predict routing class $\widehat c_{\mathrm r}\gets\arg\max_{c\in\mathcal C_t}q_t(c\mid x)$
    \STATE Retrieve $\widehat e\gets g_t(\widehat c_{\mathrm r})$ and predict $\widehat y\gets\arg\max_{c\in\mathcal C_t}\rho^{\widehat e}_t(c\mid x)$
  \ENDFOR
\ENDFOR
\RETURN $\{(\Theta^{\mathrm{exp}}_t,g_t,R_t)\}_{t=1}^{T}$ and the corresponding predictions
\end{algorithmic}
\end{algorithm*}

Algorithm~\ref{alg:supp_mosaic_pipeline} summarizes the procedure.
The implementation first records the class-to-owner commitment events
in a causal pass and replays them at the same stream positions during
expert adaptation. At each session boundary, the expert state and
finalized map are paired with a fresh Router fitted on cumulative FIT
features and selected on cumulative VAL features. The resulting
matched state $\mathcal{M}_t$ is evaluated on Official TEST over the
currently exposed classes.

\subsection{Persistent Ownership and Paired Expert Adaptation}
\label{sec:supp_expert_implementation}

\myPara{Causal allocation statistics.}
The visual affinity models each class by a diagonal Gaussian.
Given $n_c$ eligible observations and the running second central
moment accumulator $M_{2,c,k}$ for feature coordinate $k$, we use
the regularized variance
\begin{equation}
\widehat v_{c,k} =
\max\!\left(
  v_{\min},
  \frac{M_{2,c,k}+\kappa v_0}{\max(n_c-1,0)+\kappa}
\right),
\end{equation}
with $v_{\min}=10^{-4}$, $v_0=10^{-3}$, and $\kappa=2$.
The mixture weights are $(0.4,0.4,0.2)$ for visual, response, and
semantic affinity. The frozen-CLIP softmax is computed on the
exposed classes, embedded in the global class coordinates with
zeros elsewhere, and incorporated into the running arithmetic
mean. Existing profiles persist as the exposed set grows.

\myPara{Commitment and persistent ownership.}
The first $M$ committed classes seed distinct experts according to
their deterministic commitment order. Each subsequent class is
assigned to the non-full expert maximizing the implemented
affinity--competition score. Any exposed class that remains
uncommitted at a session boundary is assigned using only the causal
evidence available at that boundary. Once established, its ownership
remains fixed:
\begin{equation}
g_{n'}(c)
=
g_n(c),
\qquad
n'\geq n.
\label{eq:supp_owner_persistence}
\end{equation}
Persistent ownership therefore gives every recurring class a stable
expert update path throughout the stream.

\myPara{Warm adaptation and EFB conversion.}

Before the EFB transition, one paired set of vision and text LoRA
factors is optimized with the symmetric CLIP pair loss. The transition
is triggered once 30 CIFAR-100 classes or 60 ImageNet-R classes have
each accumulated at least eight eligible observations. In a minibatch
that crosses this point, the prefix through the triggering observation
supplies the warm anchors, and later assigned observations can supply
owner-local anchors for updates within the same minibatch.

For one adapted projection, let
$\mathbf{A}_{\mathrm{warm}}
=\mathbf{U}\boldsymbol{\Sigma}\mathbf{V}^{\top}$.
The warm update is converted into a shared basis and an initial
owner-local factor as
\begin{equation}
\begin{aligned}
\mathbf{A}_{\mathrm{sh}}
&=
\mathbf{V}^{\top},
\\
\mathbf{B}_{0}
&=
(\mathbf{B}_{\mathrm{warm}}\mathbf{U})
\boldsymbol{\Sigma},
\\
\mathbf{R}
&=
\mathbf{B}_{\mathrm{warm}}
\mathbf{A}_{\mathrm{warm}}
-
\mathbf{B}_{0}
\mathbf{A}_{\mathrm{sh}},
\\
\mathbf{B}_{\mathrm{loc}}
&=
\mathbf{B}_{0}
+
\mathbf{R}
\mathbf{A}_{\mathrm{sh}}^{\top},
\\
\mathbf{B}_{\mathrm{loc}}
\mathbf{A}_{\mathrm{sh}}
&=
\mathbf{B}_{\mathrm{warm}}
\mathbf{A}_{\mathrm{warm}}.
\end{aligned}
\label{eq:supp_efb_conversion}
\end{equation}
Every owner expert is initialized from
$\mathbf{B}_{\mathrm{loc}}$, after which the shared basis is frozen.
This conversion preserves the learned warm transformation while
creating independent owner-local adaptation factors for subsequent expert
updates.

The conversion was numerically verified in FP32. The maximum relative
reconstruction errors were $1.63\times10^{-7}$ on CIFAR-100 and
$1.44\times10^{-7}$ on ImageNet-R. The corresponding maximum logit
differences were $1.53\times10^{-5}$ and $1.72\times10^{-5}$, with
$100\%$ prediction agreement between the warm and converted models on
both datasets.

\myPara{Owner-local optimization.}
After the transition, the effective projection for expert $e$ is
\begin{equation}
\widetilde{\mathbf{W}}^{m}_{\ell,e}
=
\mathbf{W}^{m}_{\ell,0}
+
\mathbf{B}^{m}_{\ell,e}
\mathbf{A}^{m}_{\ell,\mathrm{sh}},
\qquad
m\in\{v,t\}.
\label{eq:supp_efb_owner_weight}
\end{equation}

For an owner-$e$ update, let $\mathcal I_e$ index the eligible
anchors assigned to that owner. From the image--class logits, we
gather one text column for each minibatch label, preserving repeated
labels, to obtain the square pair matrix $S$. The objective is
\begin{equation}
\mathcal L_{\mathrm{exp}}^{e}
=
\tfrac12\left[
  \operatorname{CE}_{\mathcal I_e}(S)
  +
  \operatorname{CE}_{\mathcal I_e}(S^\top)
\right],
\label{eq:supp_owner_loss}
\end{equation}
where each cross-entropy term uses the diagonal targets for its
selected rows and all eligible pairs in its denominator.
During an owner update, the corresponding anchor image embeddings
and owner text embeddings are differentiable, and the remaining
minibatch embeddings are detached. An eligible sample that is still
awaiting commitment updates class statistics and can act as a
detached negative. AdamW updates the owner's local vision and text
factors only.

\subsection{FVS Construction and Router Selection}
\label{sec:supp_router_implementation}

\myPara{FVS evidence.}
At session boundary $t$, the persistent primitives in
Equation~\ref{eq:supp_frozen_primitive} are reconstructed into the
complementary frozen-state, visual-spectrum, and semantic-spectrum
representation
\begin{equation}
\mathbf{h}^{\mathrm{FVS}}_t(x)
=
\left[
\mathbf{h}^{F}(x);
\mathbf{h}^{V}_t(x);
\mathbf{h}^{S}_t(x)
\right]
\in
\mathbb{R}^{768+2C}.
\label{eq:supp_fvs_compact}
\end{equation}
Here, $\mathbf{h}^{F}$ is the frozen 768-dimensional visual state,
$\mathbf{h}^{V}_t$ contains similarities to cumulative FIT-derived
visual prototypes, and $\mathbf{h}^{S}_t$ contains frozen CLIP
similarities to text prototypes. Entries corresponding to unexposed
classes are masked. Full FVS inputs have 968 dimensions on CIFAR-100 and
1168 on ImageNet-R, reflecting their class counts.

Visual prototypes and normalization statistics are estimated
exclusively from cumulative FIT evidence and are then applied
unchanged to FIT, VAL, and evaluation features.

\myPara{Router fitting and selection.}
An independently initialized Router is fitted at every session
boundary. A shared 512-dimensional representation feeds a class head
$\mathbf{r}_t(x)\in\mathbb{R}^{C}$ and a training-time owner head
$\mathbf{o}_t(x)\in\mathbb{R}^{M}$. For a FIT sample $(x,y)$, the
training objective is
\begin{equation}
\begin{aligned}
\mathcal{L}_{\mathrm{router}}(x,y)
&=
\operatorname{CE}
\left(
\mathbf{o}_t(x),
g_t(y)
\right)
\\
&\quad+
\lambda_{\mathrm{cls}}
\operatorname{CE}_{\mathcal{C}_t}
\left(
\mathbf{r}_t(x),
y
\right),
\qquad
\lambda_{\mathrm{cls}}=4.
\end{aligned}
\label{eq:supp_router_loss_compact}
\end{equation}
The owner objective aligns the shared representation with persistent
expert ownership, while the class objective preserves fine-grained
evidence for class-mediated retrieval. Only Router parameters are
updated during Router fitting.

The deployed epoch is selected by cumulative VAL owner
cross-entropy:
\begin{equation}
k_t^{\star}
=
\operatorname*{arg\,min}_{k}
\mathcal{L}^{\mathrm{VAL}}_{\mathrm{own}}(t,k).
\label{eq:supp_router_selection_compact}
\end{equation}
The selected checkpoint is deployed directly. Each session-boundary
Router is trained independently rather than warm-started from the
preceding session, and no post-selection refitting on
FIT${}\cup{}$VAL is performed.

\subsection{Session-Consistent Task-Free Inference}
\label{sec:supp_inference_implementation}

\myPara{Matched deployment state.}
Inference after session $t$ uses the components associated with the
same state $\mathcal{M}_t$. These include the expert checkpoint,
finalized ownership map, VAL-selected Router, exposed-class mask,
FIT-derived prototypes and normalizer, and frozen text prototypes.

For an input $x$, the Router first predicts an intermediate routing
class, whose persistent owner retrieves one paired expert:
\begin{equation}
\begin{aligned}
\widehat c_{r,t}(x)
&=
\operatorname*{arg\,max}_{c\in\mathcal{C}_t}
q_t(c\mid x),
\\
\widehat e_t(x)
&=
g_t\!\left(\widehat c_{r,t}(x)\right),
\\
\widehat y_t(x)
&=
\operatorname*{arg\,max}_{c\in\mathcal{C}_t}
\rho^{\widehat e_t(x)}_t(c\mid x).
\end{aligned}
\label{eq:supp_inference_compact}
\end{equation}

The routing class $\widehat c_{r,t}(x)$ retrieves an expert through the
persistent class-to-expert map. The selected paired expert produces the
final prediction $\widehat y_t(x)$ over all exposed classes. The auxiliary
owner head is used only during Router training.

Each input activates exactly one expert. Inference receives no task or
session identity, oracle owner, expert mixture, or oracle reranking
information. This class-mediated retrieval keeps expert-side computation
independent of the number of experts in the bank at each session boundary.

Official TEST evaluation is read-only: it does not modify the expert
bank, ownership map, Router, prototypes, normalizer, or optimizer
states. All baselines use the same frozen stream realizations and
all-seen evaluation interface while retaining their method-specific
trainable states and inference mechanisms for predictions on the exposed
classes.

\begin{table*}[!t]
\centering
\caption{
Per-seed stability of Full MOSAIC. Final and
$E_{\mathrm{auc}}$ are reported for all five formal seeds.
Aggregate rows report mean $\pm$ sample standard deviation.
All per-seed results and aggregate statistics are reported as percentages.
}
\label{tab:supp_per_seed_performance}
\par\smallskip

\scriptsize
\setlength{\tabcolsep}{4pt}
\renewcommand{\arraystretch}{0.92}

\begin{minipage}[t]{0.47\textwidth}
\centering
\textbf{CIFAR-100}\par
\smallskip
\begin{tabular}{ccc}
\toprule
Seed & Final & $E_{\mathrm{auc}}$ \\
\midrule
0    & 80.240 & 85.867 \\
1    & 79.580 & 85.645 \\
2    & 80.260 & 85.752 \\
42   & 79.400 & 85.692 \\
3407 & 79.490 & 85.006 \\
\midrule
Mean $\pm$ Std
& $79.794{\pm}0.421$
& $85.592{\pm}0.338$ \\
\bottomrule
\end{tabular}
\end{minipage}
\hfill
\begin{minipage}[t]{0.47\textwidth}
\centering
\textbf{ImageNet-R}\par
\smallskip
\begin{tabular}{ccc}
\toprule
Seed & Final & $E_{\mathrm{auc}}$ \\
\midrule
0    & 80.017 & 84.118 \\
1    & 80.650 & 84.694 \\
2    & 80.133 & 85.128 \\
42   & 79.950 & 84.369 \\
3407 & 79.450 & 83.902 \\
\midrule
Mean $\pm$ Std
& $80.040{\pm}0.429$
& $84.442{\pm}0.484$ \\
\bottomrule
\end{tabular}
\end{minipage}
\end{table*}

\section{Additional Experiments and Mechanistic Analyses}
\label{sec:supp_additional_experiments}

This section provides three complementary forms of evidence for
MOSAIC: stability across formal stream realizations, component-level
validation and hyperparameter robustness on CIFAR-100, and mechanistic
analyses of expert allocation, persistent specialization, EFB
adaptation, and task-free routing. Unless stated otherwise, all
analyses reuse the frozen configurations, checkpoints, feature
records, ownership maps, and prediction outputs from the formal runs.
Post-selection sweeps and alternative inference policies are used only
to characterize the reported model and do not modify its deployed
configuration used in the main paper.

\subsection{Per-Seed Stability}
\label{sec:supp_per_seed}

Table~\ref{tab:supp_per_seed_performance} reports Full MOSAIC over
five frozen stream seeds $\{0,1,2,42,3407\}$ on CIFAR-100 and
ImageNet-R. Final accuracy and deployed AUC are recomputed from
the archived ten-session trajectories using the evaluation rules in
Section~\ref{sec:supp_evaluation_metrics}. Their sample standard
deviations are below $0.5$ percentage points on both datasets.
Seeds vary class order, blurry redistribution, and within-session
sample order.

\begin{table}[t]
\centering
\caption{
Full MOSAIC all-seen accuracy (\%) at each session boundary.
Each row reports the mean $\pm$ sample standard deviation over the five
formal stream seeds.
}
\label{tab:supp_full_session_trajectory}
\footnotesize
\begin{tabular}{@{}ccc@{}}
\toprule
Session & CIFAR-100 & ImageNet-R \\
\midrule
1 & $95.24\pm2.13$ & $91.30\pm1.39$ \\
2 & $90.62\pm1.39$ & $86.70\pm1.67$ \\
3 & $88.43\pm1.88$ & $86.30\pm0.89$ \\
4 & $86.78\pm1.38$ & $85.41\pm1.02$ \\
5 & $85.64\pm0.65$ & $84.71\pm0.48$ \\
6 & $84.77\pm0.84$ & $84.49\pm0.76$ \\
7 & $83.57\pm0.85$ & $83.37\pm1.09$ \\
8 & $82.27\pm0.38$ & $82.30\pm0.68$ \\
9 & $80.74\pm0.53$ & $81.13\pm0.75$ \\
10 & $79.79\pm0.42$ & $80.04\pm0.43$ \\
\bottomrule
\end{tabular}
\end{table}

The per-session accuracy curves use arithmetic means over the five
seeds without smoothing. Table~\ref{tab:supp_full_session_trajectory}
gives session-end means and sample standard deviations for Full
MOSAIC. The all-seen evaluation set expands as classes are exposed.
In the fixed ImageNet-R cohort introduced in session~9, class-macro
accuracy is $75.04\%$ at introduction and $74.06\%$ at the final
session, averaged over the same five seeds.

\subsection{Paired Allocation and Inference Controls}
\label{sec:supp_paired_controls}

\myPara{Paired allocation.}

For each seed in $\{0,1,2\}$, we subtract the deployed AUC of
$\alpha=0$ from that of $\alpha=0.25$ on the same stream. The paired
differences are $+0.053\pm0.295$ percentage points on CIFAR-100 and
$+0.386\pm0.097$ on ImageNet-R (mean $\pm$ sample standard
deviation). The differences are positive for two CIFAR-100 seeds
and all three ImageNet-R seeds. In a separate capacity-matched
control with $M=10$ experts, MOSAIC achieves $85.34\%$ AUC and Session
achieves $82.89\%$ with the same number of available experts.

\myPara{Router-only and zero-shot transfer.}
On three matched CIFAR-100 seeds, using the Router class head for
final classification gives $82.65\%$ final accuracy and $86.97\%$
AUC, compared with $80.03\%$ and $85.75\%$ for hard-routed MOSAIC.
The prediction audit recorded $474$ Router errors corrected by the
selected expert and $1{,}260$ correct Router predictions overturned.
In a separate zero-shot experiment, offline ensembling of $20$
CIFAR-100-trained experts gives $74.17\%$ accuracy on ImageNet-R and
$46.86\%$ on ImageNet-Sketch. Frozen CLIP gives $72.10\%$ and
$45.30\%$, respectively. The offline evaluation uses no target-domain
training.

\begin{table*}[!t]
  \centering
  \caption{
    CIFAR-100 component ablations over seeds $\{0,1,2\}$.
    We report Final and $E_{\mathrm{auc}}$ as mean $\pm$ sample standard deviation.
    $O_{\mathrm{auc}}$ measures prescribed-owner competence and
    $R_{\mathrm{auc}}$ measures owner-routing accuracy.
    $\Delta E_{\mathrm{auc}}$ averages the variant-minus-Full difference
    over matched seeds. Values are percentages, and bold identifies the
    Full MOSAIC reference.
  }
  \label{tab:supp_cifar100_ablation}

  \scriptsize
  \setlength{\tabcolsep}{3.5pt}
  \renewcommand{\arraystretch}{0.90}

  \begin{tabular*}{\textwidth}{
    @{\extracolsep{\fill}}
    lcccc
    @{}
  }
    \toprule
    Variant
      & Final $\uparrow$
      & $E_{\mathrm{auc}}$ $\uparrow$
      & $O_{\mathrm{auc}}/R_{\mathrm{auc}}$ $\uparrow$
      & $\Delta E_{\mathrm{auc}}$ \\
    \midrule

    \multicolumn{5}{l}{\itshape Persistent allocation} \\[-1pt]

    \textbf{Full Model}
      & $\mathbf{80.027{\pm}0.387}$
      & $\mathbf{85.755{\pm}0.111}$
      & $\mathbf{92.722/87.126}$
      & $\mathbf{0.000}$ \\

    Session$^{\dagger}$
      & $76.130{\pm}0.714$
      & $82.892{\pm}0.764$
      & $83.865/90.230$
      & $-2.863$ \\

    Similarity
      & $76.570{\pm}0.615$
      & $83.516{\pm}0.205$
      & $88.398/89.913$
      & $-2.239$ \\

    Random
      & $79.700{\pm}0.277$
      & $85.135{\pm}0.290$
      & $91.877/87.593$
      & $-0.620$ \\

    \midrule
    \multicolumn{5}{l}{\itshape Early-Frozen paired experts} \\[-1pt]

    w/o EFB
      & $78.557{\pm}0.175$
      & $82.032{\pm}0.610$
      & $86.134/87.126$
      & $-3.723$ \\

    Unfrozen EFB
      & $70.360{\pm}2.304$
      & $76.265{\pm}1.014$
      & $84.559/87.126$
      & $-9.490$ \\

    Vision-only
      & $79.353{\pm}0.110$
      & $85.278{\pm}0.284$
      & $91.764/87.126$
      & $-0.477$ \\

    Text-only
      & $74.217{\pm}0.872$
      & $82.083{\pm}0.769$
      & $83.492/87.126$
      & $-3.671$ \\

    \midrule
    \multicolumn{5}{l}{\itshape Class-mediated routing} \\[-1pt]

    w/o $F$ $(V+S)$
      & $76.767{\pm}0.557$
      & $83.150{\pm}0.157$
      & $92.722/81.947$
      & $-2.605$ \\

    Expert Router$^{\ddagger}$
      & $78.017{\pm}0.175$
      & $84.913{\pm}0.091$
      & $92.722/85.652$
      & $-0.842$ \\

    Expert-only supervision$^{*}$
      & $78.633{\pm}0.386$
      & $85.158{\pm}0.124$
      & $92.722/86.160$
      & $-0.597$ \\

    Class-only supervision
      & $69.027{\pm}0.658$
      & $78.795{\pm}0.181$
      & $92.722/64.707$
      & $-6.960$ \\

    \bottomrule
  \end{tabular*}

  \vspace{2pt}
  \parbox{\textwidth}{\scriptsize
    $^{\dagger}$Session is a system-level temporal-organization control
    using a session-aligned 10-expert bank.
    \quad
    $^{\ddagger}$Expert Router directly predicts expert indices and
    changes the deployed retrieval path.
    \quad
    $^{*}$Expert-only supervision retains the dual-head Router but
    removes fine-grained class cross-entropy.
  }
\end{table*}

\subsection{CIFAR-100 Component Evidence and Sensitivity}
\label{sec:supp_cifar100_ablation}
\label{sec:supp_cifar100_hyper}

Table~\ref{tab:supp_cifar100_ablation} extends the ImageNet-R component
ablations in the main paper to CIFAR-100. All variants use matched
stream realizations, training schedules, Router fitting procedures,
and session-end evaluators over seeds $\{0,1,2\}$. Final accuracy and
$E_{\mathrm{auc}}$ measure deployable real-routed performance, while
$O_{\mathrm{auc}}$ and $R_{\mathrm{auc}}$ respectively isolate
prescribed-owner competence and correct-owner retrieval accuracy.

\myPara{Persistent allocation.}
Full MOSAIC improves $E_{\mathrm{auc}}$ over Session, Similarity, and
Random allocation by $2.863$, $2.239$, and $0.620$ points,
respectively. Similarity increases $R_{\mathrm{auc}}$ from $87.126$
to $89.913$ but reduces $O_{\mathrm{auc}}$ from $92.722$ to
$88.398$, directly confirming that easier owner retrieval alone does
not ensure stronger end-to-end performance. Affinity--competition
allocation instead preserves strong owner competence while maintaining
reliable retrieval, yielding the highest deployed AUC among the tested
allocation variants.

The Session variant uses a session-aligned 10-expert bank. Because
this also changes bank size, the comparison evaluates temporal
organization at the system level.

\myPara{Early-Frozen paired experts.}
EFB provides a substantial contribution to continual expert
adaptation. Full MOSAIC improves $E_{\mathrm{auc}}$ by $3.723$ points
over the variant without EFB and by $9.490$ points over the variant
that continues updating the shared basis. The frozen shared reference
also improves both forgetting and BWT relative to the variant with a
continually updated shared basis on CIFAR-100.

Paired vision--language adaptation improves $E_{\mathrm{auc}}$ by
$0.477$ points over vision-only adaptation and by $3.671$ points over
text-only adaptation. The vision branch supplies most of the
dataset-specific adaptation, while the paired text branch provides a
consistent complementary benefit and preserves the intended
cross-modal specialization.

\myPara{Class-mediated routing.}
Adding frozen-state evidence $F$ leaves prescribed-owner competence
unchanged while increasing $R_{\mathrm{auc}}$ from $81.947$ to
$87.126$ and improving $E_{\mathrm{auc}}$ by $2.605$ points.
Class-mediated retrieval also improves $E_{\mathrm{auc}}$ by $0.842$
points over direct expert-index routing, supporting the use of
class-grounded evidence for expert selection.

The joint Router objective improves $E_{\mathrm{auc}}$ by $0.597$
points over the owner-level-only control and by $6.960$ points over
class-only supervision. Owner supervision establishes the primary
alignment with persistent ownership, while fine-grained class
supervision contributes complementary evidence for class-mediated
retrieval during task-free inference.

Because forgetting and BWT depend on the strength of initial learning,
they are interpreted jointly with Final accuracy and
$E_{\mathrm{auc}}$. Full MOSAIC achieves the highest $E_{\mathrm{auc}}$ among the
reported CIFAR-100 component controls.

\begin{table*}[!t]
\centering
\caption{
  CIFAR-100 sensitivity over seeds $\{0,1,2\}$.
  Values are mean $E_{\mathrm{auc}}$ $\pm$ sample standard deviation.
  $\Delta$ denotes
  $E_{\mathrm{auc}}^{\mathrm{Setting}}
  -E_{\mathrm{auc}}^{\mathrm{Reference}}$,
  where $\star$ marks the frozen reference setting.
  All values are percentages.
}
\label{tab:supp_cifar100_hyper_sensitivity}

\scriptsize
\setlength{\tabcolsep}{3pt}
\renewcommand{\arraystretch}{0.92}

\begin{minipage}[t]{0.31\textwidth}
\centering
\textbf{Number of experts}\par
\smallskip
\begin{tabular}{ccc}
\toprule
$M$ & $E_{\mathrm{auc}}$ & $\Delta$ \\
\midrule
5  & $84.660{\pm}0.418$ & $-1.095$ \\
10 & $85.336{\pm}0.623$ & $-0.419$ \\
20$^\star$ & $85.755{\pm}0.111$ & $0.000$ \\
25 & $85.824{\pm}0.213$ & $+0.069$ \\
50 & $85.892{\pm}0.256$ & $+0.138$ \\
\bottomrule
\end{tabular}
\end{minipage}
\hfill
\begin{minipage}[t]{0.31\textwidth}
\centering
\textbf{Allocation coefficient}\par
\smallskip
\begin{tabular}{ccc}
\toprule
$\alpha$ & $E_{\mathrm{auc}}$ & $\Delta$ \\
\midrule
0    & $85.701{\pm}0.431$ & $-0.054$ \\
0.2  & $85.701{\pm}0.195$ & $-0.053$ \\
0.25$^\star$ & $85.755{\pm}0.111$ & $0.000$ \\
0.5  & $84.959{\pm}0.064$ & $-0.795$ \\
0.8  & $83.532{\pm}0.340$ & $-2.223$ \\
1.0  & $83.516{\pm}0.205$ & $-2.239$ \\
\bottomrule
\end{tabular}
\end{minipage}
\hfill
\begin{minipage}[t]{0.31\textwidth}
\centering
\textbf{Router class loss}\par
\smallskip
\begin{tabular}{ccc}
\toprule
$\lambda_{\mathrm{cls}}$
& $E_{\mathrm{auc}}$ & $\Delta$ \\
\midrule
0  & $85.158{\pm}0.124$ & $-0.597$ \\
2  & $85.742{\pm}0.114$ & $-0.012$ \\
4$^\star$ & $85.755{\pm}0.111$ & $0.000$ \\
8  & $85.763{\pm}0.133$ & $+0.009$ \\
16 & $85.750{\pm}0.107$ & $-0.005$ \\
\bottomrule
\end{tabular}
\end{minipage}
\end{table*}

\myPara{Hyperparameter sensitivity.}
Table~\ref{tab:supp_cifar100_hyper_sensitivity} varies the expert count
$M$, allocation coefficient $\alpha$, and Router class-loss weight
$\lambda_{\mathrm{cls}}$ over seeds $\{0,1,2\}$. The formal setting
\[
(M,\alpha,\lambda_{\mathrm{cls}})
=
(20,0.25,4)
\]
was frozen before Official TEST evaluation.

Increasing $M$ from 5 to 20 raises $E_{\mathrm{auc}}$ from $84.660$
to $85.755$. Increasing the bank further to 25 or 50 experts changes
$E_{\mathrm{auc}}$ by at most $0.138$ points. The formal $M=20$
setting is therefore the smallest expert bank on the observed
performance plateau, capturing nearly all specialization benefit
without unnecessary expert expansion. Larger banks further improve
$O_{\mathrm{auc}}$ while leaving $R_{\mathrm{auc}}$ nearly unchanged,
consistent with the specialization--retrieval trade-off.

Across $\alpha\in\{0,0.2,0.25\}$, $E_{\mathrm{auc}}$ differs by only
$0.054$ points. The selected joint setting nevertheless outperforms
the affinity-dominated settings $\alpha\in\{0.8,1\}$ by more than
$2.2$ points, confirming the importance of retaining sufficient
inter-class competition in the allocation objective.

For
$\lambda_{\mathrm{cls}}\in\{2,4,8,16\}$,
$E_{\mathrm{auc}}$ varies by at most $0.021$ points. The formal
configuration lies within this stable range of tested class-loss weights on CIFAR-100.

\subsection{Mechanistic Evidence}
\label{sec:supp_mechanistic_diagnostics}
\label{sec:supp_allocation_geometry}
\label{sec:supp_specialization_efb}
\label{sec:supp_routing_diagnostics}

\myPara{Routing and prescribed-owner accuracy.}
Fix a session and evaluate both inference paths on the same test
samples. Let $d$ be the fraction that only the prescribed owner
classifies correctly and $u$ the fraction that only the routed
expert classifies correctly. With $o$, $e$, and $r$ denoting
prescribed-owner accuracy, deployed accuracy, and correct-owner
routing accuracy, respectively, we have
\begin{equation}
e=o-d+u,\qquad |e-o|\leq d+u\leq 1-r.
\label{eq:supp_routing_accuracy_bound}
\end{equation}

The two paths give the same prediction whenever routing selects
the prescribed owner. Let $\widehat c_{\rm r}$ be the Router's
class prediction and $g_t$ the fixed ownership map. With
$Q_{cc'}=\Pr(\widehat c_{\rm r}=c'\mid y=c)$, the owner-routing
accuracy is
\begin{equation}
r=\sum_{c\in\mathcal C_t}\Pr(y=c)
  \sum_{\substack{c'\in\mathcal C_t\\g_t(c')=g_t(c)}} Q_{cc'} .
\label{eq:supp_routing_confusion}
\end{equation}
Thus a class error stays correct at the owner level whenever the
two classes share an expert. One expert makes owner selection
trivial. A distinct expert for every class makes owner selection
equivalent to class prediction.

\myPara{Owner-local gradients.}
When two strongly competing classes have different owners, their
positive anchors update different local factors after EFB freezing.
The symmetric pair loss still uses the eligible minibatch
comparison pool, including detached examples from other owners.
This separates the owner-local gradient updates while retaining
cross-owner comparisons during contrastive training.

\begin{figure}[!t]
  \centering
  \includegraphics[
    width=\columnwidth,
    keepaspectratio
  ]{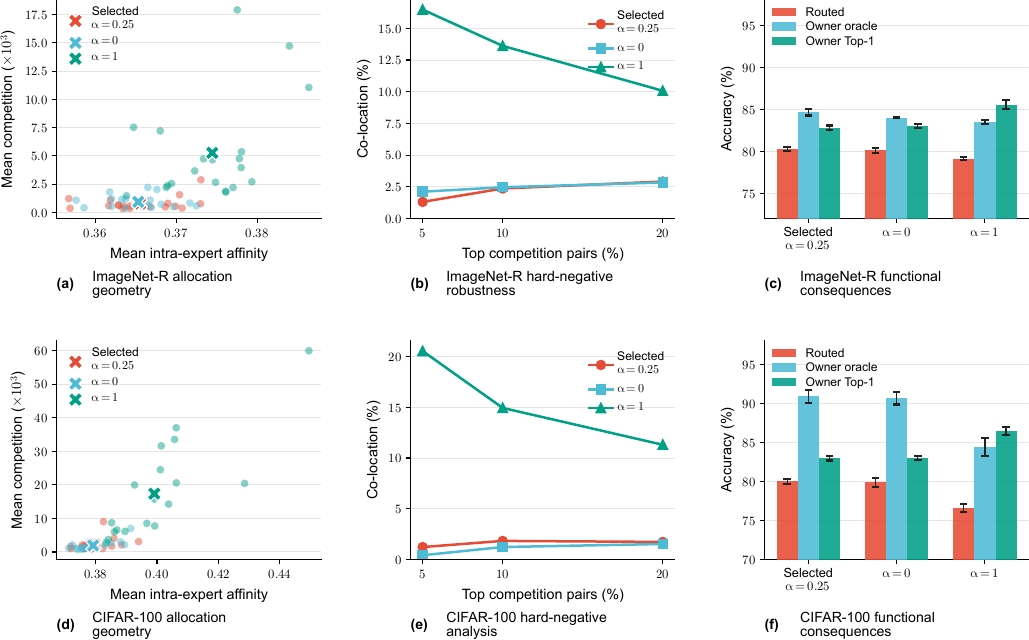}
  \caption{
    Within-expert affinity, hard-negative co-location, and routing
    outcomes on ImageNet-R and CIFAR-100 for the selected ($\alpha=0.25$),
    competition-only ($\alpha=0$), and affinity-only ($\alpha=1$)
    allocations on matched streams.
  }
  \label{fig:supp_allocation_geometry}
\end{figure}

\myPara{Allocation geometry.}
Figure~\ref{fig:supp_allocation_geometry} compares the selected
allocation $\alpha=0.25$ with the competition-dominated endpoint
$\alpha=0$ and the affinity-dominated endpoint $\alpha=1$. On both
datasets, the selected regime retains greater within-expert coherence
than the purely competition-driven endpoint while avoiding the strong
grouping bias and hard-negative co-location produced by the
affinity-dominated endpoint.

These geometric differences correspond directly to the functional
trade-off identified in the main paper. Affinity-dominated groups are
easier to retrieve but provide weaker prescribed-owner competence,
whereas competition-dominated groups separate difficult class pairs
more strongly but retain less shared routing evidence. The selected
allocation preserves both useful coherence and within-expert
discriminability, producing the strongest end-to-end balance.

\myPara{Persistent specialization and EFB.}

\begin{figure}[!t]
  \centering
  \includegraphics[
    width=\columnwidth,
    keepaspectratio
  ]{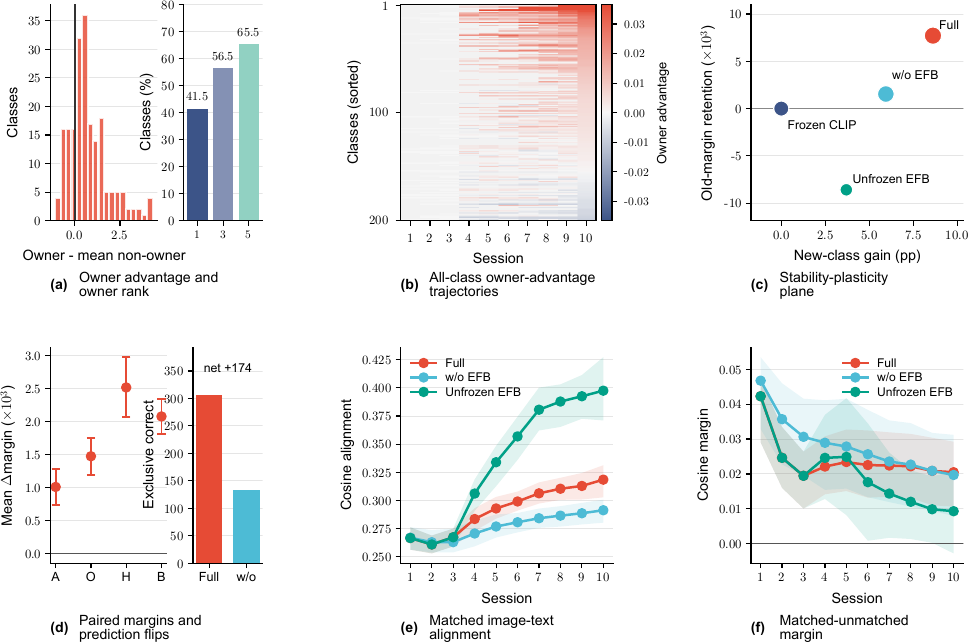}
  \caption{
    Persistent specialization and EFB adaptation. Panels show
    assigned-owner competence, class-wise trajectories, stability and
    plasticity, prediction margins on matched samples, and cross-modal
    discrimination.
  }
  \label{fig:supp_specialization_efb}
\end{figure}

In the rank diagnostic in Figure~\ref{fig:supp_specialization_efb}(a),
the assigned owner ranks first for $41.5\%$ of classes and in the
top five for $65.5\%$. In the all-expert comparison without learned
routing or owner-specific masks, assigned owners outperform
non-owners on the same classes by $29.4$ percentage points on
CIFAR-100 and $10.1$ on ImageNet-R on average. These measures capture
two aspects of specialization: rank among all experts and the
accuracy gap to the non-owner average.

The class-wise trajectories exhibit heterogeneous temporal patterns,
while EFB consistently provides the most favorable balance between
new-class adaptation and old-class retention. Relative to removing or
continuing to update the shared basis, EFB produces more corrected
predictions and stronger margin improvements on difficult matched
samples.

The cross-modal analysis further shows that absolute matched
image--text alignment alone does not determine classification quality.
The margin between the matched text prototype and its strongest unmatched
competitor provides a clearer explanation. This supports the role of EFB
in preserving discriminative cross-modal structure.

\myPara{EFB initialization.}
In the initialization comparison, the warm-start SVD, random basis,
and pretrained-weight basis achieve final accuracy/AUC of
$80.03\%$/$85.75\%$, $78.78\%$/$83.35\%$, and
$79.49\%$/$84.29\%$, respectively, on CIFAR-100. The corresponding
ImageNet-R results are $80.26\%$/$84.65\%$, $77.65\%$/$82.24\%$,
and $78.67\%$/$82.95\%$.

\begin{figure}[!t]
  \centering
  \includegraphics[
    width=\columnwidth,
    keepaspectratio
  ]{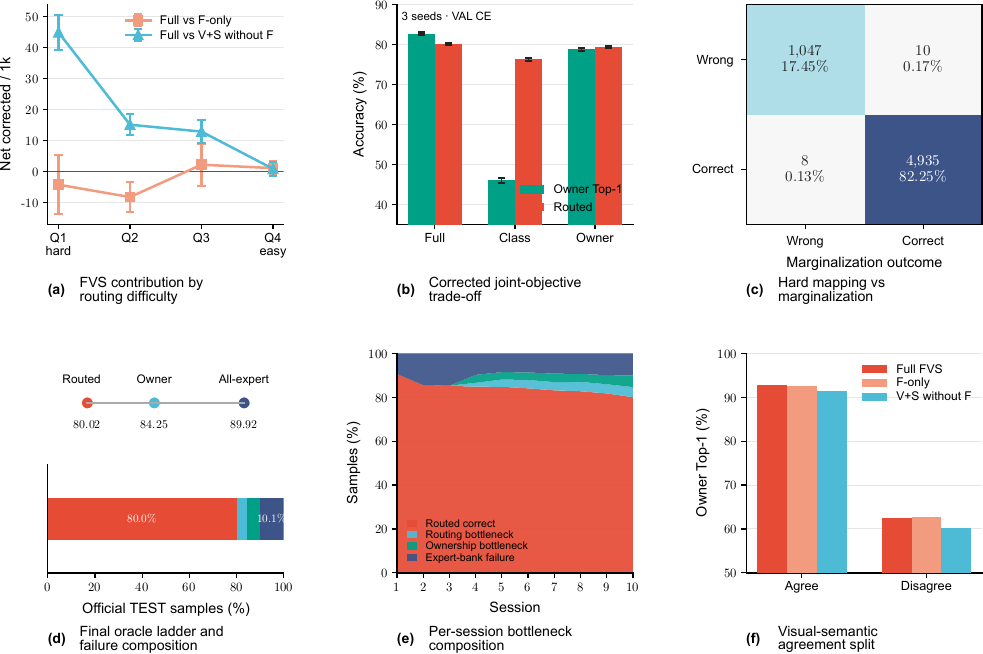}
  \caption{
    Mechanistic evidence for task-free routing, including FVS
    contributions, Router-objective controls, hard mapping versus
    posterior marginalization, and end-to-end performance
    decomposition across the continual stream.
  }
  \label{fig:supp_routing_diagnostics}
\end{figure}

\myPara{Task-free routing.}
Figure~\ref{fig:supp_routing_diagnostics} shows that full FVS evidence
improves over both reduced evidence configurations, with the clearest
benefit on the most difficult routing subsets. Samples whose visual
and semantic evidence disagree remain systematically harder, showing
why complementary frozen-state, visual-spectrum, and
semantic-spectrum cues jointly support reliable owner retrieval on
difficult inputs.

The owner-level-only control quantifies the contribution of
fine-grained class supervision. Hard class-to-owner mapping and
posterior marginalization agree on nearly all samples and yield
similar accuracy in the reported diagnostic. The deployed rule
uses the Router's top-ranked class to retrieve exactly one paired expert
via the persistent ownership map.

Finally, the performance ladder and per-session decomposition quantify
complementary sources of remaining performance headroom across Router
retrieval, persistent ownership, and expert-bank competence. These
results show that deployable accuracy is determined by their
coordination rather than by routing accuracy alone, directly supporting
MOSAIC's joint treatment of expert organization, specialization, and
retrieval in its deployed inference pipeline.

\subsection{Resource Use}
\label{sec:supp_experiment_resources}

The main comparison evaluates complete systems on matched streams.
Table~\ref{tab:supp_experiment_resources} reports MOSAIC's persistent
frozen-feature cache, incremental deployment package, expert bank
and Router parameters, and cumulative cost of ten Router fits.
Per-image FLOPs cover route-first inference with a single retrieved
expert. The formal cached evaluator scores the entire expert bank
before applying the retrieval rule.

\begin{table}[t]
\centering
\caption{MOSAIC resource use under the formal configurations.
The Router FLOPs are included in the route-first total.}
\label{tab:supp_experiment_resources}
\par\smallskip
\footnotesize
\begin{tabular}{@{}lrr@{}}
\toprule
Resource & CIFAR-100 & ImageNet-R \\
\midrule
Frozen-feature cache (MB) & 236 & 143 \\
Bank and Router (M params.) & 10.39 & 5.63 \\
Incremental deployment (MB) & 48.45 & 32.96 \\
Ten Router fits (s) & 262 & 56 \\
Route-first (GFLOPs/image) & 70.963 & 70.731 \\
Router (MFLOPs/image) & 1.118 & 1.426 \\
\bottomrule
\end{tabular}
\end{table}

\subsection{Additional Stream and Backbone Checks}
\label{sec:supp_stream_backbone_checks}

\myPara{Stream variation.}
We tested $11$ conditions with seed~0, varying the blur ratio,
class order, and number of sessions. Across blur ratios
$\{0.1,0.3,0.5,0.7\}$, final accuracy ranges from $79.78\%$ to
$80.87\%$, and AUC from $85.46\%$ to $86.28\%$. Across six class
orders, the corresponding ranges are $79.53$--$80.99\%$ and
$83.82$--$87.22\%$. With $5$, $10$, and $20$ sessions, final accuracy
is $81.69\%$, $79.78\%$, and $79.53\%$, respectively. The
$20$-session condition also changes the disjoint-class count from
$50$ to $40$. These single-seed checks describe sensitivity to the tested
stream conditions in the Si-Blurry protocol.

\myPara{Larger CLIP backbone.}
With CLIP ViT-L/14, MOSAIC obtains final accuracy
$86.274 \pm 0.342\%$ and AUC $90.412 \pm 0.442\%$ over five
CIFAR-100 seeds. These results describe performance with a larger
CLIP backbone.

\section{Limitations and Broader Impact}
\label{sec:supp_limitations}

\myPara{Scope of persistent organization.}
The Si-Blurry protocol specifies class identities and their
exposure schedule in advance while permitting classes to recur
across sessions. Persistent ownership gives recurring classes a
fixed update and retrieval path. The expert bank caps the number
of classes assigned to each expert. Open-world class discovery
and indefinitely growing label spaces would require a mechanism
for expanding the bank or revising its assignments.

\myPara{Long-stream scalability.}
Expert adaptation uses a single pass through the raw-image stream.
At session boundaries, Router optimization reuses cumulative
frozen FIT features and checkpoint selection uses cumulative VAL
features. This avoids re-encoding the retained images while
increasing the feature storage and optimization cost as the
stream grows. The measured costs are reported in
Section~\ref{sec:supp_experiment_resources}.

\myPara{Efficient routing and foundation-model dependence.}
Route-first deployment activates one paired expert per input.
The cost of the Router and all-seen scoring also depends on the
exposed label space. In the routing diagnostic, hard class-to-owner
mapping and posterior marginalization achieve similar accuracy.
Evaluating additional experts at inference would increase the
expert-side computation.

MOSAIC uses frozen CLIP representations for allocation evidence,
Router construction, and cross-modal initialization, and consequently
inherits the coverage and representation limitations of the pretrained
backbone. Its retained feature records should also be managed as
persistent representations under appropriate access, retention, and
deletion policies. The results support benchmark-scale continual
visual classification under the evaluated protocols. Broader deployment
requires validation in the intended setting.

\end{document}